\documentclass[10pt,twocolumn,letterpaper]{article}
\PassOptionsToPackage{hyphens}{url}
\usepackage{latexml}
\iflatexml
  \usepackage{caption,xcolor}
  \usepackage[numbers,sort&compress]{natbib}
\else
  \usepackage[pagenumbers]{cvpr}
\fi
\iflatexml\else\usepackage{CJKutf8}\fi
\newif\ifbilingual\bilingualfalse
\newcommand{\zhpara}[1]{\ifbilingual\par\smallskip\begingroup\normalfont #1\par\endgroup\smallskip\fi}
\newcommand{\zhcaption}[1]{\ifbilingual\par\smallskip #1\fi}
\usepackage{amsmath,amssymb,booktabs,graphicx,colortbl}
\usepackage{placeins,float}
\usepackage{stfloats}
\iflatexml\else
\makeatletter
\renewcommand\paragraph{\@startsection{paragraph}{4}{\z@}%
  {.5em}{-0.5em}{\normalfont\normalsize\bfseries}}
\makeatother
\fi

\definecolor{cvprblue}{rgb}{0.21,0.49,0.74}
\usepackage[pagebackref,breaklinks,colorlinks,allcolors=cvprblue]{hyperref}
\title{SERA: Coupling Representative Selection and Budget Allocation\\
for Video Token Compression}
\iflatexml
\author{\shortstack[c]{Yangjian Chen, Yiting Wang, Libin Ma, Baokun Pan, Xing Gao\textsuperscript{*}\\
Kuaishou Technology, Hangzhou, China\\
{\small \{chenyangjian, wangyiting09, mada03, panbaokun, shishan05\}@kuaishou.com}\\
\url{https://yjchen3250.github.io/SERA-Page/}}}
\else
\author{Yangjian Chen\quad Yiting Wang\quad Libin Ma\quad Baokun Pan\quad Xing Gao\thanks{Corresponding author.}\\
Kuaishou Technology, Hangzhou, China\\
{\ttfamily\small\{chenyangjian, wangyiting09, mada03, panbaokun, shishan05\}@kuaishou.com}\\[0.4em]
{\small\url{https://yjchen3250.github.io/SERA-Page/}}
}
\fi
\date{}

\iflatexml\else
\makeatletter
\patchcmd{\@maketitle}{\vspace*{24pt}}{\vspace*{12pt}}{}{\PackageError{arxiv-layout}{Title spacing patch failed}{}}
\patchcmd{\@maketitle}{\vspace*{12pt}\end{center}}{\vspace*{6pt}\end{center}}{}{}
\makeatother
\AddToHook{shipout/after}{%
  \ifnum\value{page}=6\relax
    \global\textfloatsep=6pt plus 2pt minus 2pt\relax
    \global\dbltextfloatsep=6pt plus 2pt minus 2pt\relax
    \global\intextsep=4pt plus 2pt minus 2pt\relax
  \fi
  \ifnum\value{page}=8\relax
    \global\textfloatsep=14pt plus 2pt minus 2pt\relax
    \global\dbltextfloatsep=14pt plus 2pt minus 2pt\relax
    \global\intextsep=12pt plus 2pt minus 2pt\relax
  \fi
}

\fi

\begin{document}
\iflatexml\else\begin{CJK*}{UTF8}{gbsn}\fi
\maketitle
\ifbilingual
\fi
\begin{abstract}
Video large language models have advanced video understanding, but redundant visual tokens limit their inference efficiency. Token compression methods often select representatives and allocate budgets using separate criteria, without explicitly accounting for how well the selected tokens preserve scene context and temporal changes. We introduce SERA (State--Event Representation and Allocation), a training-free framework that couples representative selection and budget allocation through a shared reconstruction criterion. For each candidate region, SERA selects a representative token by minimizing the larger of its normalized state and change-weighted event reconstruction errors. The resulting regional costs guide spatial partitioning and frame-level token allocation under a shared budget. Across eleven benchmarks spanning general, temporal, and long-video understanding, SERA achieves state-of-the-art mean accuracy in Qwen3-VL-8B comparisons at all seven evaluated retention rates ranging from 5\% to 30\%, with 32- and 64-frame inputs. With 32 input frames and only 5\% of visual tokens retained, SERA preserves 90.5\% of the uncompressed accuracy on average while maintaining competitive inference efficiency. The results on LLaVA-OneVision-7B, LLaVA-Video-7B, and the larger Qwen3.5-27B further demonstrate the effectiveness of SERA across model families and scales.

\zhpara{}
\end{abstract}

\begin{figure}[!t]
 \centering
 \iflatexml
 \includegraphics[width=\textwidth]{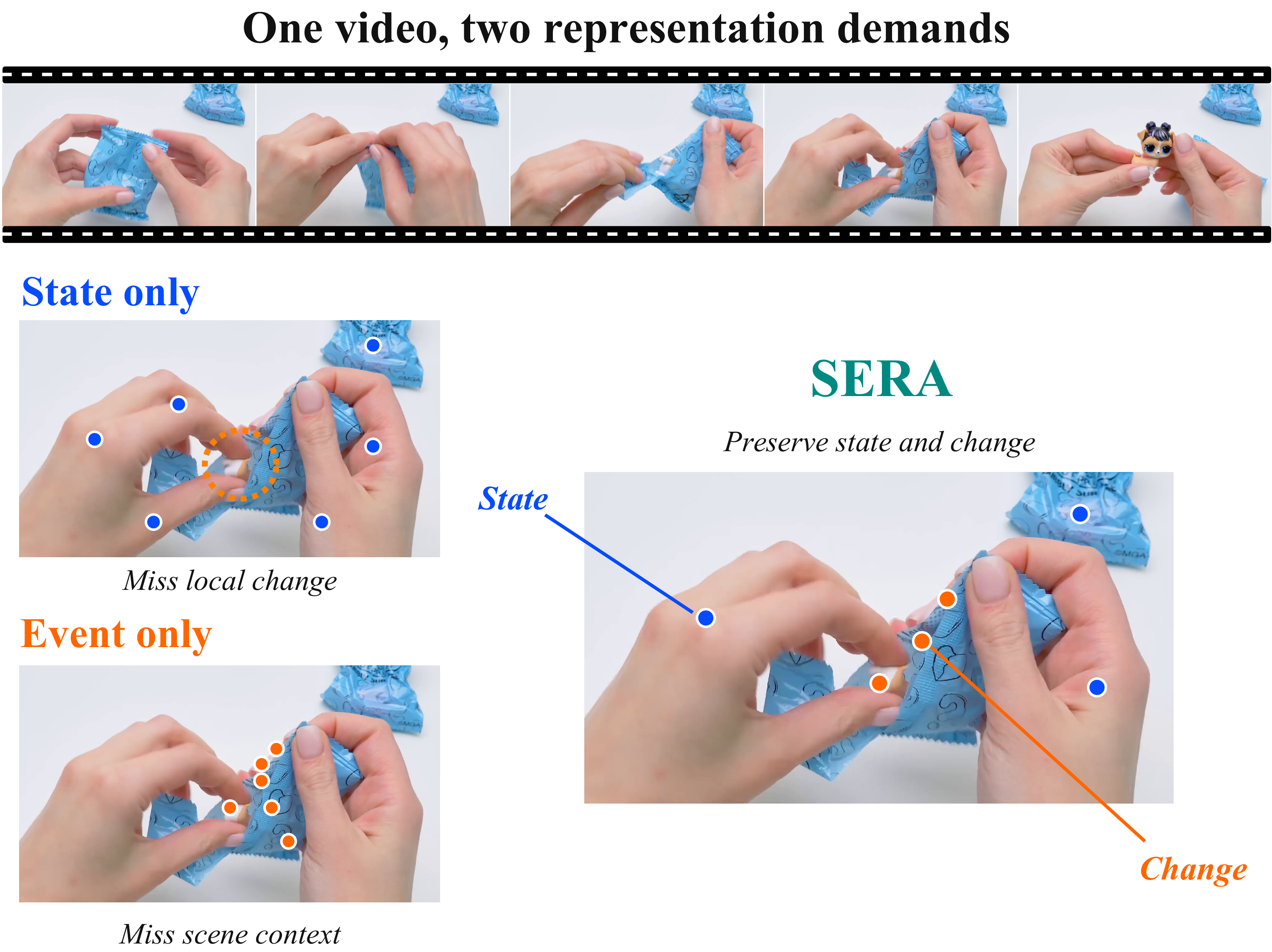}
 \else
 \includegraphics[width=\columnwidth]{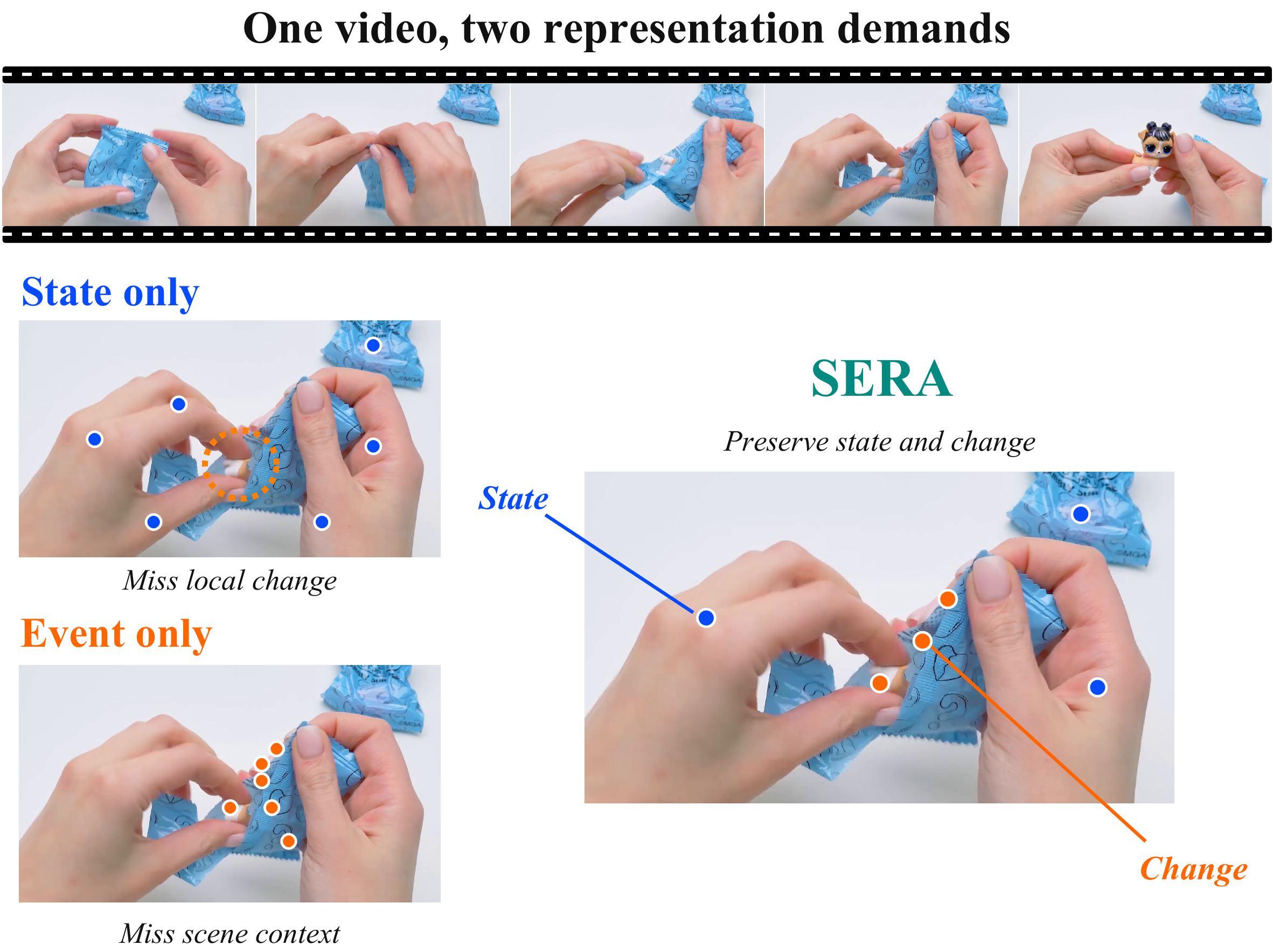}
 \fi
\caption{\textbf{Preserving state and change.} SERA selects representatives by jointly evaluating scene state and local change under a shared token budget.\zhcaption{}}
 \label{fig:motivation}
\end{figure}

\newcommand{\seraBenchmarkOverviewFigure}{%
\begin{figure*}[!t]
 \centering
 \iflatexml
 \includegraphics[width=1.6\textwidth]{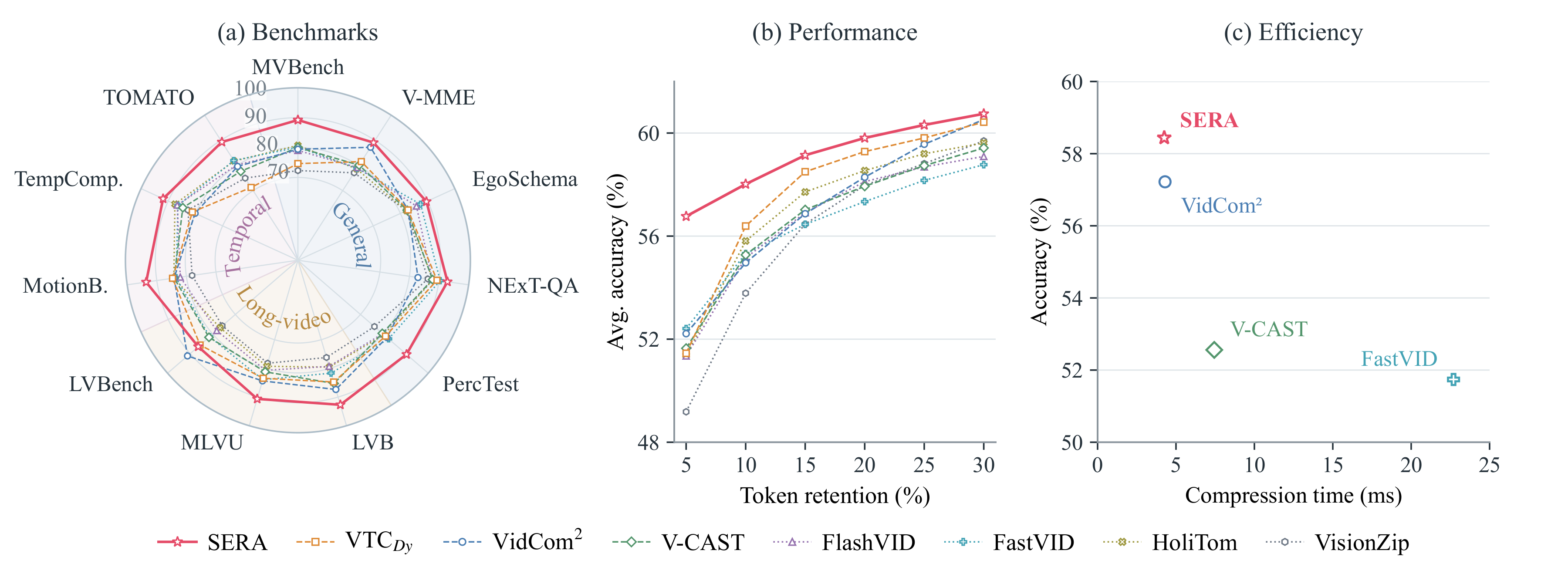}
 \else
 \includegraphics[trim=0 6pt 0 0,clip,width=\textwidth]{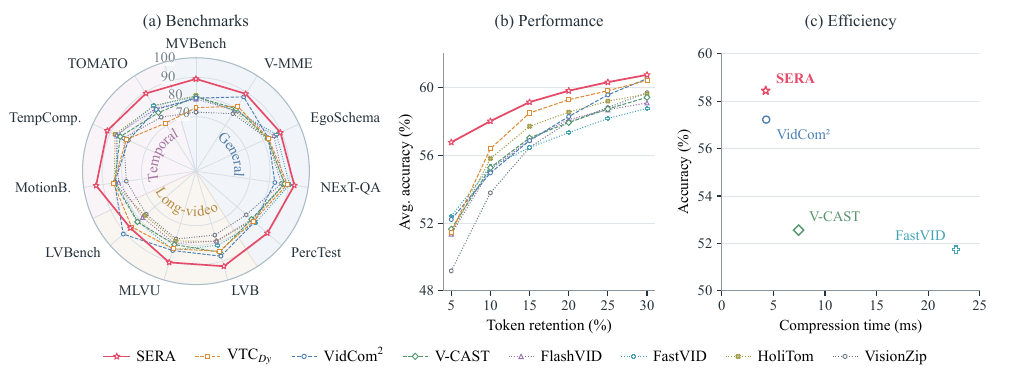}
 \fi
\caption{\textbf{Accuracy and compression cost.} Qwen3-VL-8B, 32 frames. (a) Per-benchmark accuracy relative to Full. (b) Eleven-benchmark mean accuracy across token retention rates. (c) Video-MME accuracy versus compression time, showing higher accuracy at comparable cost. Panels (a,c) use 5\% retention.\zhcaption{}}
 \label{fig:radar}\label{fig:rates}
\end{figure*}%
}
\iflatexml\else\seraBenchmarkOverviewFigure\fi

\section{Introduction}
\zhpara{}
\label{sec:introduction}
Video large language models support question answering and reasoning over video content~\cite{bai2025qwen3vl,maaz2024videochatgpt,jin2024chatunivi,lin2024videollava,cheng2024videollama2,bai2025qwen25vl}. Encoding more frames or increasing their spatial resolution yields longer visual token sequences and raises inference costs. Token compression alleviates this overhead by reducing the visual sequence fed into the language model~\cite{liu2025vidcom,shen2025fastvid,shang2025prumerge,dhouib2025pact,yang2025libra}.

\zhpara{}

A video can remain visually similar while its meaning changes. Tearing open a package to reveal a toy involves local changes within a largely stable scene (Fig.~\ref{fig:motivation}). Understanding this action requires preserving the scene context---the hands, package, and toy---along with the local changes. Under tight token budgets, a representative of the dominant appearance may miss a small changing part, while one focused on change may lose contextual information. Scene state and temporal change must be retained in the same limited token set.

\zhpara{}

Existing token compressors select or merge tokens based on importance, diversity, and spatiotemporal redundancy~\cite{yang2025visionzip,liu2025vidcom,shen2025fastvid,fan2026flashvid,shao2025holitom,alvar2025divprune}. Adaptive allocation distributes capacity using codec bitcost or temporal curvature~\cite{fang2026vtc,lin2026vcast}, while coverage-based methods assess how compact representations preserve content~\cite{cho2026floc}. Allocating a shared video budget requires connecting these decisions: how faithfully can the selected tokens represent each region at different spatial granularities and token budgets?

\zhpara{}

Our key insight is that \emph{capacity should follow the fidelity attainable by the selected representatives}. A region may need additional tokens when no single original token adequately preserves both its scene context and dynamic changes. Finer partitions provide alternative representatives, whose reconstruction costs quantify the value of the additional capacity. This unifies representative selection, spatial granularity, and frame allocation under a shared fidelity criterion.

\zhpara{}

We introduce \textbf{SERA}, a framework for \emph{State--Event Representation and Allocation} that requires neither training nor a text query. SERA assesses each original-token candidate using state reconstruction and change-weighted event reconstruction, selecting the one that minimizes the larger normalized error within its region. The selected token and its reconstruction error form a representation candidate at that spatial scale. A shared-budget tree cut selects coarse or fine regional representations across the remaining frames according to their reconstruction costs. Since each selected region outputs one original token, this joint decision simultaneously governs representative selection, spatial granularity, and frame-level token quotas.

\zhpara{}

Across eleven benchmarks, SERA achieves state-of-the-art average accuracy in Qwen3-VL-8B comparisons at all seven retention rates from 5\% to 30\% for both 32- and 64-frame inputs. Under the 5\% retention rate with 32 frames, it leads on ten benchmarks and retains 90.5\% of Full accuracy, averaged over benchmark-wise ratios (Fig.~\ref{fig:rates}). On Video-MME under this configuration, compression incurs 4.25\,ms per question, reducing end-to-end latency by 16.8\% relative to the Full baseline. We further validate across model families and scales with LLaVA-OneVision-7B, LLaVA-Video-7B and Qwen3.5-27B, demonstrating consistent performance gains.

\zhpara{}

\iflatexml\seraBenchmarkOverviewFigure\fi

Three main contributions are as follows:
\zhpara{}
\begin{itemize}
 \item \textbf{Coupled representation and allocation.}We frame video token compression as a regional representation selection problem under a shared token budget. Each candidate region yields an original-token representative and its state–event reconstruction cost. A unified tree-cut formulation jointly decides retained representatives, spatial granularity, and frame-level token quotas.
 \zhpara{}
 \item \textbf{A criterion for complementary video evidence.} SERA performs state and change-weighted event reconstruction over the same original-token candidate. Minimizing the larger normalized error balances the two complementary signals, and normalization across the full P stream enables cost comparison across spatial scales and frames.
 \zhpara{}
 \item \textbf{Accuracy retention and inference efficiency.} Evaluations across eleven benchmarks demonstrate SERA’s effectiveness across different token retention rates, model families, and scales, together with efficient inference. Controlled ablations further support the value of its unified objective and coupled allocation.

\zhpara{}
\end{itemize}

\section{Related Work}
\zhpara{}
\label{sec:related}
\paragraph{Selecting and merging visual tokens.}

\zhpara{}
Visual token reduction aims to exploit redundancy across different stages of multimodal models~\cite{zhang2025sparsevlm,xing2025vico,ye2025atpllava,yang2025topv}. VisionZip selects informative tokens upstream of the language model, whereas FastV prunes tokens guided by early language-model attention~\cite{yang2025visionzip,chen2024fastv}. Video compression methods further leverage temporal structure~\cite{tao2025dycoke,huang2025prunevid,hyun2025sttm,ju2026forestprune}: VidCom\(^2\)~\cite{liu2025vidcom} adapts compression according to spatiotemporal token distinctiveness; FastVID~\cite{shen2025fastvid} couples temporally ordered segmentation with density-based selection; FrameFusion~\cite{fu2025framefusion} integrates similarity-based merging and importance-aware pruning; FlashVID~\cite{fan2026flashvid} performs tree-based spatiotemporal merging, and HoliTom~\cite{shao2025holitom} compresses tokens both prior to and inside the language model. SERA operates upstream of the language model, yet it scores each region via the original token selected as its representative. Critically, the representative’s reconstruction error is directly incorporated into the allocation objective, linking content selection to the token capacity required to encode the corresponding visual content.

\zhpara{}

\paragraph{Temporal organization and change evidence.}

\zhpara{}
Temporal structure provides a formal framework for video token compression~\cite{liu2025kvtp,yashima2026remora}. Visual Token Coding introduces I/P roles and feature-residual coding, its dynamic variant further adjusts input resolution and token allocation~\cite{fang2026vtc}. METok incorporates event information across multiple inference stages~\cite{wang2025metok}, while codec-inspired compression methods exploit motion vectors, residuals~\cite{sarkar2026cope}, and inter-frame reference dependencies~\cite{sheng2026codec}.Fre-Res combines spatial anchors with frequency-domain temporal residuals and a learned adapter~\cite{feng2026freres}. V-CAST leverages curvature for temporal allocation and dual-anchor scoring for spatial token selection~\cite{lin2026vcast}. SERA adopts I/P organization to form compressed temporal anchors, yet it evaluates the remaining frames via state–event fidelity. Its event term weights the reconstruction of current features by temporal change, enabling joint assessment of dynamic content and scene context from the same original token candidate.

\zhpara{}

\paragraph{Representation quality and capacity.}

\zhpara{}
Coverage and reconstruction metrics quantify how compact representations preserve content. FLoC maximizes facility-location coverage over the original token set under a cardinality budget, with token selection confined within temporal blocks~\cite{cho2026floc}. NovaCov integrates per-frame coverage and historical novelty via a bounded reference bank, enabling causal compression decisions under a per-frame token budget~\cite{duan2026novacov}. SERA optimizes spatial partitions across all P frames for video inputs. Each region selects one original representative token, chosen to minimize the maximum of its normalized state error and change-weighted event reconstruction error. Normalization over the full P stream renders regional costs comparable across scales and frames. A shared-budget tree-cut formulation jointly determines representatives, spatial granularity, and frame-level quotas. The key distinction of SERA lies in leveraging the same attainable state–event cost for both regional representation selection and capacity allocation.

\zhpara{}

\section{Method}
\zhpara{}
\label{sec:method}
SERA couples token selection and allocation by optimizing the regional representations retained under a shared token budget (Fig.~\ref{fig:method}). Each candidate region carries an original-token representative and its attainable state--event cost. Selecting regions across P frames determines token identities, spatial granularity, and frame-level token quotas.

\zhpara{}

\begin{figure*}[!t]
 \centering
 \iflatexml
 \includegraphics[width=1.6\textwidth]{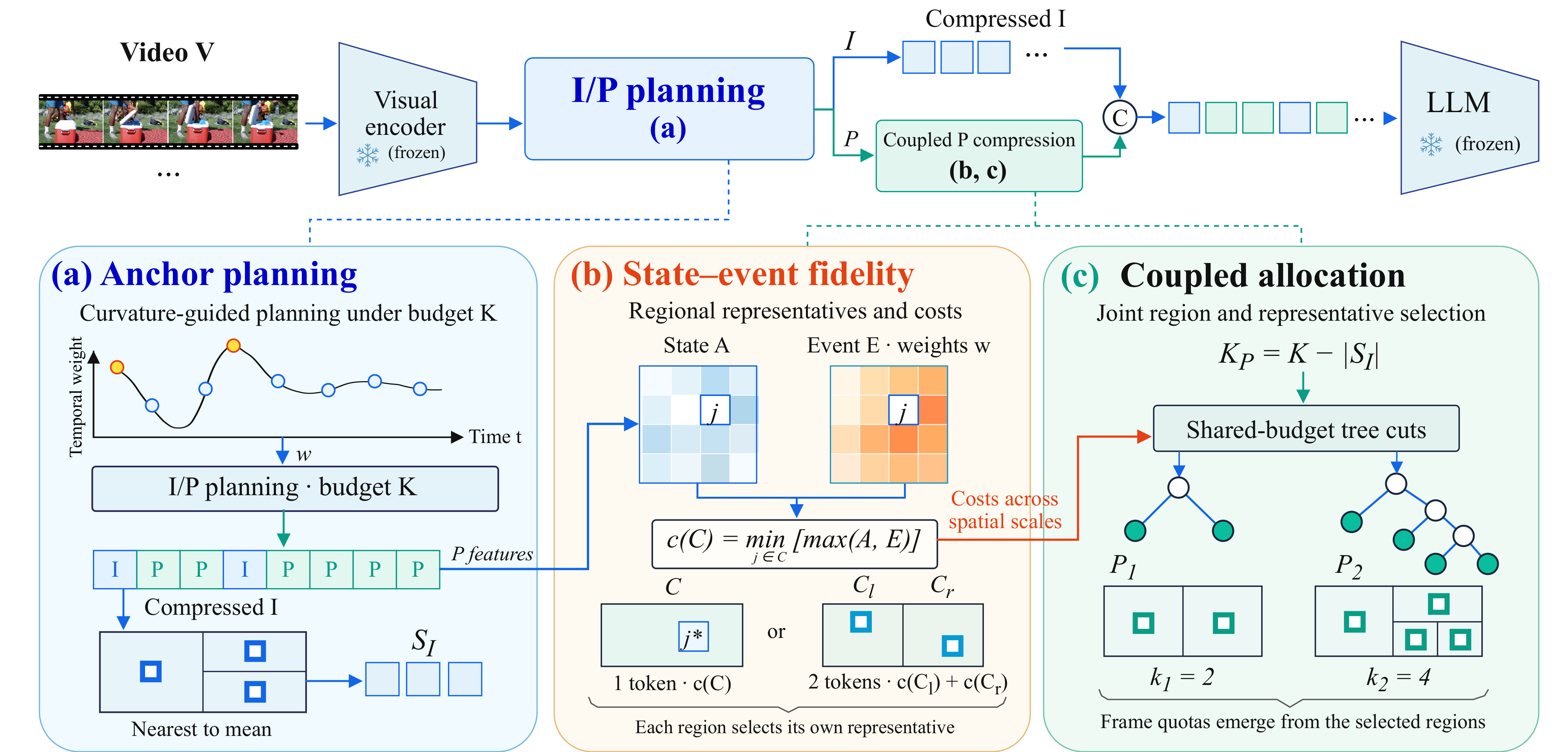}
 \else
 \includegraphics[width=\textwidth]{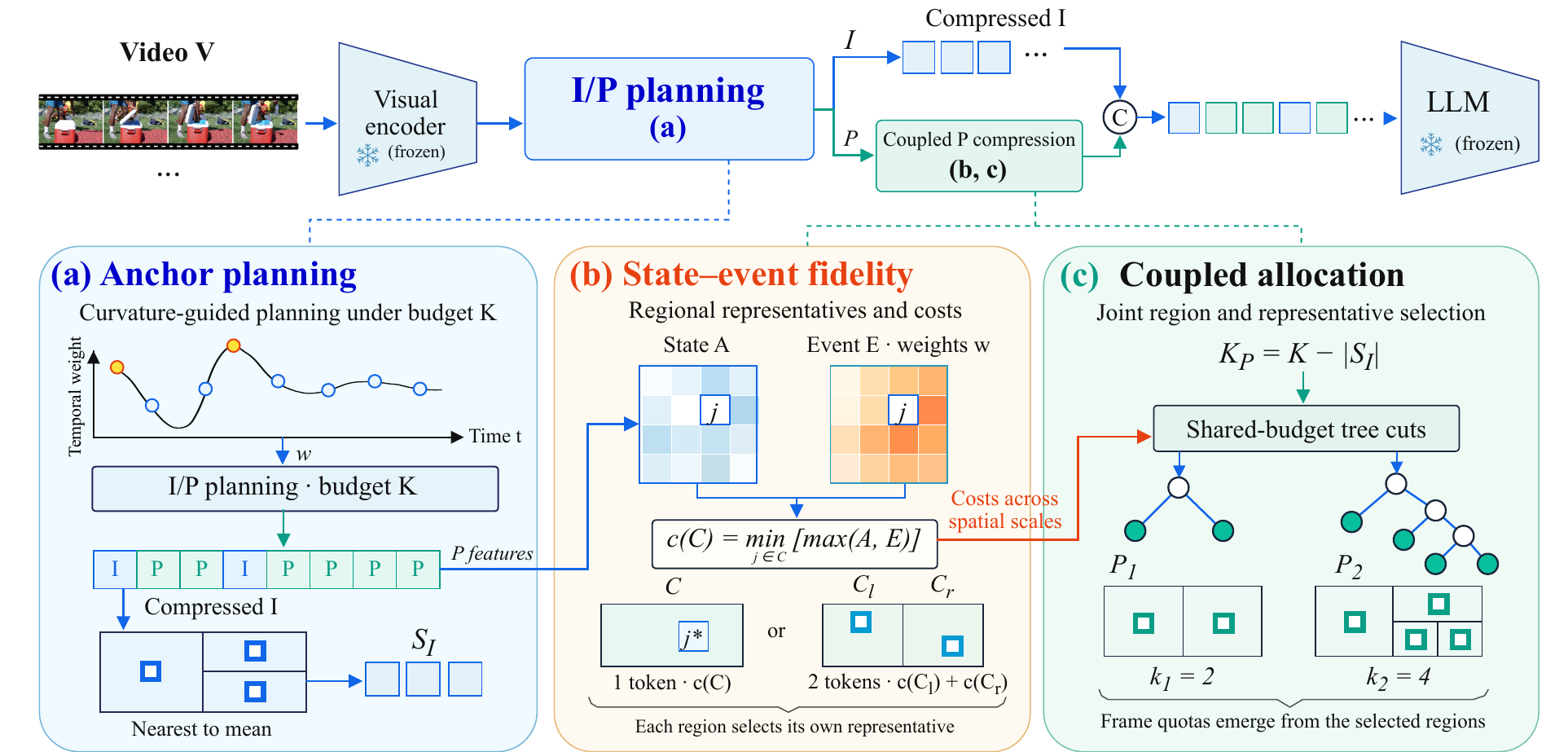}
 \fi
\caption{\textbf{Coupling representation and allocation in SERA.} (a) Temporal guidance selects I anchors, which are compressed into regional representatives. (b) State--event fidelity determines the representative and cost of each candidate P region. (c) Shared-budget tree-cut formulation jointly select regions and their representatives, determining spatial granularity and frame-level token quotas. The retained I and P tokens are concatenated and passed to the frozen language model.\zhcaption{}}
 \label{fig:method}
\end{figure*}

\subsection{Compression setting}
\zhpara{}
A frozen vision encoder and merger produce $T$ visual steps with $N$ tokens each. Let $f_{t,i}\in\mathbb R^d$ be an original feature and $x_{t,i}$ its unit-normalized version. I/P frames below refer to encoded steps; Qwen3-VL typically maps 32 RGB frames to 16 steps. Given an integer video budget $K$, compression selects

\zhpara{}
\begin{equation}
 \mathcal S\subseteq\{(t,i):1\leq t\leq T,\ 1\leq i\leq N\},
 \qquad |\mathcal S|=K.
 \label{eq:budget}
\end{equation}
SERA evaluates representation costs using unit-normalized features and passes the selected original features, with their original positions, to the language model.

\zhpara{}

\subsection{Compressed anchors under a video budget}
\zhpara{}
\label{sec:anchors}
Compressed anchors provide scene references while leaving capacity for the remaining video. Following visual token coding~\cite{fang2026vtc}, selected steps take the I role and undergo spatial compression. Their placement uses the temporal field

\zhpara{}
\begin{equation}
 w_{t,i}=\kappa_{t,R}\,q_{t,R}\,s_{t,i},\qquad i\in R.
 \label{eq:weight}
\end{equation}
For coarse region $R$, $\kappa$ measures trajectory turning, $q$ summarizes neighboring regional speeds, and $s$ measures local raw-feature change. The product of these terms emphasizes coincident regional evolution and local change. The temporal weighting incorporates context from neighboring frames (Appendix~\ref{sec:temporal-details}).

\zhpara{}

Starting from the first step, the planner adds anchors that reduce omitted temporal weight after reallocating the fixed video budget. Trials use within-region sums of squared errors on I-state features and P-step feature differences; Appendix~\ref{sec:anchor-search} details the search.

\zhpara{}

I anchors also consume a compressed token budget. Within each selected I region $C$, we retain the original token nearest the mean of its normalized state features:

\zhpara{}
\begin{equation}
 j_t^I(C)=\operatorname*{arg\,min}_{j\in C}
 \|x_{t,j}-\bar x_t(C)\|_2^2.
 \label{eq:irepresentative}
\end{equation}
Let $\mathcal I$ be the resulting I-step set, $\mathcal S_I$ its retained indices, and $\mathcal P$ the remaining steps. The remaining P-stream budget is

\zhpara{}
\begin{equation}
 K_P=K-|\mathcal S_I|
 \label{eq:pbudget}
\end{equation}
The state--event optimization assigns this remaining capacity across P-frame regions.

\zhpara{}

\subsection{State--event representation}
\zhpara{}
\label{sec:cost}
A useful regional cost must reflect both the scene context and the changing content that a retained token represents. For each candidate region $C$ in a P frame, we evaluate the same original candidate $j\in C$ under two reconstruction views. The state error measures how faithfully it represents all current features in the region:

\zhpara{}
\begin{equation}
 A_t(C,j)=\frac{1}{Z_s}\sum_{i\in C}\|x_{t,i}-x_{t,j}\|_2^2,
 \qquad Z_s=|\mathcal P|N.
 \label{eq:state}
\end{equation}
The event error evaluates the same reconstruction while emphasizing positions with stronger temporal change:

\zhpara{}
\begin{align}
 E_t(C,j)&=\frac{1}{Z_e}\sum_{i\in C}w_{t,i}\|x_{t,i}-x_{t,j}\|_2^2,
 \label{eq:event}\\
 Z_e&=\sum_{t\in\mathcal P}\sum_{i=1}^N w_{t,i}.\nonumber
\end{align}
The normalizers are defined over the entire P stream and remain fixed as regions and frame quotas change. All allocation alternatives therefore use a common error scale; the cost of a region reflects its contribution to the full-stream reconstruction. If $Z_e=0$, we set $E_t(C,j)=0$, reducing the criterion to state reconstruction.

\zhpara{}

Event fidelity thus measures current-feature reconstruction weighted by temporal change. Because each region emits one token, both views must evaluate the \emph{same candidate}; optimizing them independently could select different tokens. SERA minimizes the worse normalized error:

\zhpara{}
\begin{align}
 j_t^*(C)&=\operatorname*{arg\,min}_{j\in C}
 \max\{A_t(C,j),E_t(C,j)\},\label{eq:representative}\\
 c_t(C)&=\max\{A_t(C,j_t^*(C)),E_t(C,j_t^*(C))\}.
 \label{eq:cost}
\end{align}
The pair $(j_t^*(C),c_t(C))$ connects representation to allocation: it specifies the retained token and its reconstruction error. We compute this pair at every tree node. Keeping a coarse region $C$ uses one token at cost $c_t(C)$; keeping its two children uses two tokens at cost $c_t(C_l)+c_t(C_r)$, with each child choosing its own representative. These costs compare the representations available at different spatial resolutions (Fig.~\ref{fig:method}b).

\zhpara{}

The minimax form makes the balance between the two views explicit:

\zhpara{}
\begin{equation}
 \max\{A,E\}=\frac{A+E}{2}+\frac{|A-E|}{2}.
 \label{eq:balance}
\end{equation}
The Joint objective combines average error with an imbalance penalty, favoring balanced state and event fidelity at a given average error. State, Event, and Mean ablation variants test these ingredients in Sec.~\ref{sec:ablation}.

\zhpara{}

\begin{table*}[!b]
\centering
\caption{\textbf{Accuracy across eleven benchmarks.} Qwen3-VL-8B, 32 frames; accuracy (\%). Rates denote visual-token retention; Full is uncompressed. Avg. averages all eleven benchmarks equally. Bold and underline mark the best and second-best compressed scores at each rate.\zhcaption{}}
\label{tab:qwen-main-32}
\label{tab:rates}
\setlength{\tabcolsep}{3pt}
\renewcommand{\arraystretch}{1.13}
\resizebox{\textwidth}{!}{%
\begin{tabular}{@{}llrrrrrrrrrrrr@{}}
\toprule
 & & \multicolumn{5}{c}{General} & \multicolumn{3}{c}{Temporal} & \multicolumn{3}{c}{Long-video} & \\
\cmidrule(lr){3-7}\cmidrule(lr){8-10}\cmidrule(lr){11-13}
Rate & Method & V-MME & MVBench & NExT-QA & PercTest & EgoSchema & TempComp. & MotionB. & TOMATO & MLVU & LVB & LVBench & Avg.\\
\midrule
100\% & Full & 65.59 & 68.70 & 82.23 & 73.09 & 65.20 & 74.11 & 61.72 & 34.70 & 62.86 & 60.36 & 39.44 & 62.55\\
\midrule
25\% & VisionZip & 59.70 & 65.65 & 79.87 & 67.93 & \underline{63.40} & \underline{71.39} & 57.54 & \underline{33.29} & 57.95 & 54.67 & 35.57 & 58.81\\
 & HoliTom & 59.74 & 65.60 & 79.81 & 68.49 & \underline{63.40} & \textbf{71.84} & 58.04 & \textbf{34.57} & 57.70 & 55.95 & 36.02 & 59.20\\
 & FastVID & 58.15 & 64.33 & 79.10 & 67.22 & 61.40 & 70.13 & 56.94 & 32.48 & 57.73 & 56.10 & 36.22 & 58.16\\
 & VidCom$^2$ & \underline{62.30} & 65.63 & 77.66 & 68.65 & 62.20 & 70.13 & 58.89 & 32.88 & 60.02 & \underline{58.19} & \textbf{38.67} & 59.57\\
 & FlashVID & 59.48 & 65.58 & 79.08 & 67.38 & \textbf{64.80} & 70.38 & 56.92 & 32.01 & 58.12 & 55.80 & 36.02 & 58.69\\
 & V-CAST & 59.81 & 64.98 & 79.37 & 67.73 & 62.00 & 71.14 & 56.74 & 31.81 & 58.94 & 56.39 & 37.19 & 58.74\\
 & $\mathrm{VTC}_{Dy}$ & 62.19 & \textbf{66.53} & \underline{79.95} & \underline{69.19} & 62.40 & 68.92 & \underline{59.01} & 31.00 & \textbf{61.04} & \textbf{59.54} & 38.15 & \underline{59.81}\\
\rowcolor{black!5}
 & SERA (ours) & \textbf{63.52} & \underline{66.30} & \textbf{79.99} & \textbf{70.92} & 62.80 & 70.76 & \textbf{60.45} & 32.68 & \underline{60.26} & 57.37 & \underline{38.41} & \textbf{60.31}\\
\midrule
15\% & VisionZip & 56.52 & 62.13 & 78.07 & 65.72 & \textbf{63.20} & 67.97 & 54.88 & \underline{32.08} & 54.13 & 51.23 & 35.18 & 56.46\\
 & HoliTom & 57.85 & \textbf{64.45} & 78.27 & 66.89 & \underline{62.60} & \underline{69.68} & 56.67 & \textbf{33.49} & 55.71 & 54.30 & 34.93 & 57.71\\
 & FastVID & 55.63 & 62.05 & 77.78 & 65.57 & 59.60 & 68.35 & 55.48 & 31.40 & 56.10 & 54.53 & 34.54 & 56.46\\
 & VidCom$^2$ & 60.07 & 62.03 & 74.46 & 65.50 & 61.00 & 66.01 & 55.82 & 31.40 & 56.94 & 55.27 & \underline{37.06} & 56.87\\
 & FlashVID & 57.33 & 63.28 & 77.56 & 65.63 & \textbf{63.20} & 68.80 & 55.80 & 31.27 & 55.28 & 53.85 & 34.02 & 56.91\\
 & V-CAST & 57.93 & 62.28 & 77.00 & 65.11 & 61.80 & 69.43 & 56.22 & 30.19 & 57.09 & 54.53 & 35.70 & 57.03\\
 & $\mathrm{VTC}_{Dy}$ & \underline{60.30} & \underline{64.43} & \textbf{78.96} & \underline{67.85} & 60.60 & 68.04 & \underline{58.29} & 29.58 & \underline{59.65} & \textbf{58.34} & \textbf{37.44} & \underline{58.50}\\
\rowcolor{black!5}
 & SERA (ours) & \textbf{62.19} & 64.38 & \underline{78.69} & \textbf{69.61} & 61.00 & \textbf{70.00} & \textbf{59.51} & 31.74 & \textbf{59.81} & \underline{57.52} & 36.09 & \textbf{59.14}\\
\midrule
5\% & VisionZip & 50.56 & 49.68 & 70.90 & 55.68 & 53.60 & 61.33 & 48.18 & 26.01 & 49.16 & 46.00 & 29.89 & 49.18\\
 & HoliTom & 51.56 & \underline{55.48} & 72.31 & 58.75 & 53.60 & \underline{64.87} & 51.99 & 28.37 & 49.83 & 48.02 & 30.28 & 51.37\\
 & FastVID & 51.74 & 55.03 & \underline{74.32} & \underline{60.27} & \underline{57.00} & 64.05 & 51.52 & \underline{28.44} & 52.77 & 49.29 & 32.09 & \underline{52.41}\\
 & VidCom$^2$ & \underline{57.22} & 54.58 & 68.15 & 59.75 & 54.00 & 59.37 & 51.94 & 27.63 & \underline{53.03} & \underline{52.73} & \textbf{35.96} & 52.21\\
 & FlashVID & 51.93 & 54.30 & 72.13 & 58.33 & 56.00 & 64.24 & 50.65 & 27.83 & 50.72 & 47.87 & 30.86 & 51.35\\
 & V-CAST & 52.56 & 55.00 & 72.20 & 58.21 & 53.80 & 62.72 & 51.94 & 26.95 & 51.04 & 51.46 & 32.21 & 51.65\\
 & $\mathrm{VTC}_{Dy}$ & 53.48 & 51.28 & 73.44 & 59.26 & 54.00 & 60.13 & \underline{52.26} & 24.73 & 52.46 & 51.16 & 33.76 & 51.45\\
\rowcolor{black!5}
 & SERA (ours) & \textbf{58.44} & \textbf{61.30} & \textbf{76.35} & \textbf{66.06} & \textbf{58.40} & \textbf{68.10} & \textbf{57.77} & \textbf{31.00} & \textbf{56.98} & \textbf{55.95} & \underline{34.09} & \textbf{56.77}\\
\bottomrule
\end{tabular}}
\end{table*}

\subsection{Coupling representation and allocation}
\zhpara{}
\label{sec:tree}
Each P frame has a binary hierarchy of rectangular regions, formed by bisecting the longest dimension. Nodes carry the representative and cost from Eqs.~\eqref{eq:representative}--\eqref{eq:cost}. A cut $\mathcal C_t$ covers the frame with disjoint regions, each emitting one representative. SERA jointly selects spatial cuts across P frames under the shared budget:

\zhpara{}
\begin{equation}
 \min_{\{\mathcal C_t\}_{t\in\mathcal P}}
 \sum_{t\in\mathcal P}\sum_{C\in\mathcal C_t}c_t(C)
 \quad\text{s.t.}\quad
 \sum_{t\in\mathcal P}|\mathcal C_t|=K_P.
 \label{eq:treeobjective}
\end{equation}
Equation~\eqref{eq:treeobjective} eliminates representative identity by substituting the optimal regional choices from Eq.~\eqref{eq:representative}. Optimizing the cuts therefore determines all three decisions: retained representatives, spatial granularity, and frame quotas $k_t=|\mathcal C_t|$. Frames gain tokens when finer partitions improve joint reconstruction. One representative may suffice even under strong temporal change.

\zhpara{}

A shared penalty $\lambda$ per retained token links keep-or-split decisions across frames:

\zhpara{}
\begin{equation}
 F_{t,\lambda}(C)=\min\!\left\{
 c_t(C)+\lambda,\,
 F_{t,\lambda}(C_l)+F_{t,\lambda}(C_r)
 \right\}.
 \label{eq:dp}
\end{equation}
Terminal nodes permit only keeping. We search for a common $\lambda$ across P trees and refine the coarser feasible cut to meet the integer budget, approximately solving Eq.~\eqref{eq:treeobjective} (Appendix~\ref{sec:solver-details}).

\zhpara{}

\subsection{Integration with frozen backbones}
\zhpara{}
Selected original features retain their sequence order and positions. For Qwen3-VL, their indices also select all three DeepStack streams. SERA operates after the full vision encoder without training or text queries; regional statistics accelerate candidate scoring (Appendix~\ref{sec:cost-details}).

\zhpara{}


\begin{table*}[!b]
\centering\small
\setlength{\tabcolsep}{3pt}
\renewcommand{\arraystretch}{1.16}
\caption{\textbf{Accuracy across video backbones.} Mean accuracy (\%) over eleven equally weighted benchmarks. Group headers give the model, frame count, and uncompressed mean (Full). Rates denote visual-token retention. Bold and underline mark the best and second-best scores in each row.\zhcaption{}}
\label{tab:cross-backbone-summary}
\begin{tabular*}{\textwidth}{@{\extracolsep{\fill}}l*{8}{c}@{}}
\toprule
Retention & VisionZip & HoliTom & FastVID & VidCom$^2$ & FlashVID & V-CAST & $\mathrm{VTC}_{Dy}$ & SERA (ours) \\
\midrule
\rowcolor{black!7}
\multicolumn{9}{l}{\strut\textbf{Qwen3-VL-8B}\quad 64 frames\quad Full: 64.65} \\
25\% & 60.84 & 60.76 & 59.04 & 61.17 & 60.47 & 60.44 & \underline{61.95} & \textbf{62.32} \\
15\% & 58.31 & 59.26 & 58.06 & 58.59 & 58.83 & 58.64 & \underline{60.51} & \textbf{61.08} \\
5\% & 50.68 & 53.88 & 54.85 & 52.30 & 53.50 & 53.85 & \underline{55.68} & \textbf{57.78} \\
\midrule
\rowcolor{black!7}
\multicolumn{9}{l}{\strut\textbf{LLaVA-OneVision-7B}\quad 32 frames\quad Full: 56.09} \\
25\% & 55.18 & 54.72 & \textbf{55.57} & \underline{55.49} & 55.31 & 55.12 & 55.34 & 55.43 \\
15\% & 54.31 & 53.86 & \underline{54.76} & 54.02 & 54.47 & 54.17 & 54.59 & \textbf{54.91} \\
5\% & 47.36 & 50.48 & \textbf{52.16} & 47.88 & 51.94 & 49.62 & 51.12 & \underline{52.07} \\
\midrule
\rowcolor{black!7}
\multicolumn{9}{l}{\strut\textbf{LLaVA-Video-7B}\quad 32 frames\quad Full: 59.07} \\
25\% & 57.53 & 56.16 & \textbf{57.59} & 56.71 & 54.59 & 57.04 & 56.56 & \underline{57.56} \\
15\% & 55.83 & 55.01 & \textbf{56.66} & 54.25 & 55.06 & 55.66 & 55.59 & \underline{56.24} \\
5\% & 47.89 & 50.86 & 53.41 & 47.79 & \underline{54.44} & 49.74 & 51.77 & \textbf{54.58} \\
\midrule
\rowcolor{black!7}
\multicolumn{9}{l}{\strut\textbf{Qwen3.5-27B}\quad 32 frames\quad Full: 68.05} \\
25\% & \underline{64.76} & 61.12 & 62.42 & 64.57 & 63.79 & 64.38 & 64.52 & \textbf{65.45} \\
15\% & 62.62 & 60.31 & 61.75 & 61.58 & 62.32 & 62.90 & \underline{62.91} & \textbf{63.99} \\
5\% & 55.25 & 58.44 & 57.95 & 54.81 & 57.21 & \underline{59.45} & 54.95 & \textbf{59.93} \\
\bottomrule
\end{tabular*}
\end{table*}

\section{Experiments}
\zhpara{}
\label{sec:experiments}
\subsection{Evaluation setting}
\zhpara{}
We evaluate frozen Qwen3-VL-8B-Instruct~\cite{bai2025qwen3vl} with 32 and 64 input frames at 5\%, 10\%, 12.5\%, 15\%, 20\%, 25\%, and 30\% retention, using the same SERA configuration across datasets. LLaVA-OneVision-7B~\cite{li2025llavaonevision}, LLaVA-Video-7B~\cite{zhang2025llavavideo}, and Qwen3.5-27B~\cite{qwen2026qwen35} are evaluated with 32 frames at token retention ratios of 25\%, 15\%, and 5\%.  

\zhpara{}

\paragraph{Benchmarks.}

\zhpara{}
Eleven benchmarks cover three complementary aspects of video understanding. \emph{General understanding} includes Video-MME~\cite{fu2025videomme}, MVBench~\cite{li2024mvbench}, NExT-QA~\cite{xiao2021nextqa}, Perception Test~\cite{patraucean2023perception}, and EgoSchema~\cite{mangalam2023egoschema}. \emph{Temporal understanding} includes TempCompass~\cite{liu2024tempcompass}, MotionBench~\cite{hong2025motionbench}, and TOMATO~\cite{shangguan2025tomato}. \emph{Long-video understanding} includes MLVU~\cite{zhou2025mlvu}, LongVideoBench~\cite{wu2024longvideobench}, and LVBench~\cite{wang2025lvbench}. We adopt the multiple-choice subsets of TempCompass and Perception Test, as well as the standard 500-question validation subset of EgoSchema. MVBench and MLVU report task-macro accuracy; all others report question-level accuracy. All scores are percentages, and cross-benchmark means weight the eleven datasets equally. Appendix~\ref{sec:benchmark-manifests} provides dataset statistics and scoring protocols.

\zhpara{}

\paragraph{Comparisons and budget definitions.}

\zhpara{}
We compare SERA with VisionZip, HoliTom, FastVID, VidCom$^2$, FlashVID, V-CAST, and $\mathrm{VTC}_{Dy}$. For each backbone and frame setting, accuracy comparisons match the actual number of visual tokens $K$ retained after all compression stages. The Full setting is uncompressed at the same frame cap. Comparison details are provided in Appendix~\ref{sec:evaluation-details}, and inference efficiency is evaluated separately in Sec.~\ref{sec:efficiency}.

\zhpara{}

For SERA, visual-token retention is $r=K/(TN)$, where $TN$ is the number of encoded visual tokens before compression and $K$ is the number retained in Eq.~\eqref{eq:budget}. All SERA ablation variants adopt the same $K$.

\zhpara{}

\subsection{Accuracy across token budgets}
\zhpara{}
SERA maintains a consistent accuracy advantage as the token budget decreases. On Qwen3-VL-8B, it achieves the highest average accuracy at all seven evaluated retention rates with both 32- and 64-frame inputs (Tables~\ref{tab:qwen-main-32}--\ref{tab:cross-backbone-summary} and Appendix~\ref{sec:qwen-results}). The advantage is particularly pronounced under tight budgets: with 32 frames, SERA outperforms the strongest competing method by 4.36 percentage points at 5\% retention, versus 0.64 at 15\% and 0.23 at 30\% (Fig.~\ref{fig:budget-margins-32}).

\zhpara{}

\begin{figure}[!htbp]
 \centering
 \iflatexml
 \includegraphics[width=\textwidth]{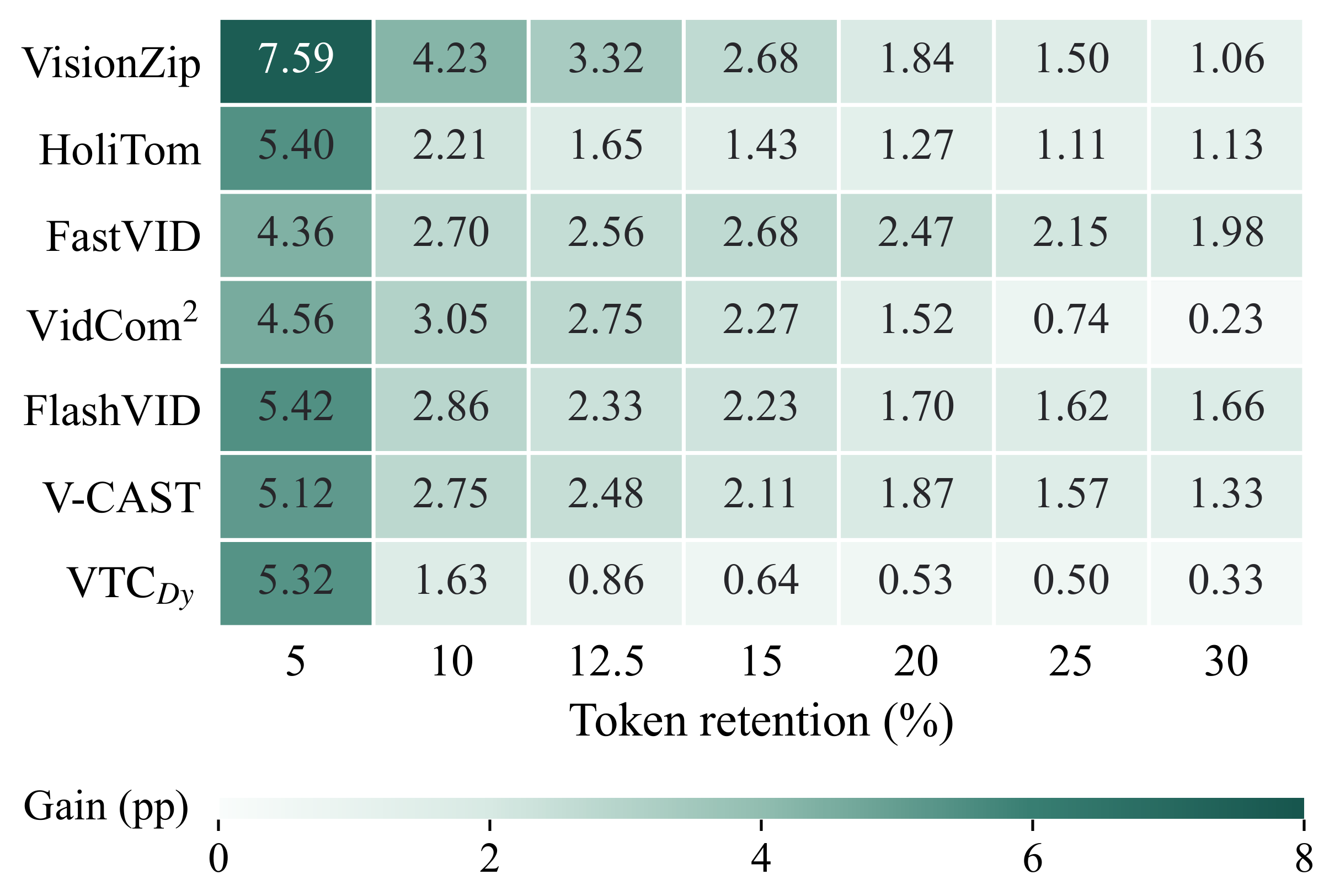}
 \else
 \includegraphics[width=\columnwidth]{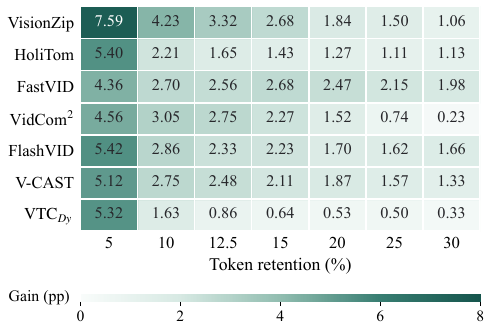}
 \fi
\caption{\textbf{Accuracy gains across token budgets.} Qwen3-VL-8B, 32 frames. Each cell reports SERA minus the corresponding baseline in eleven-benchmark mean accuracy, in percentage points.\zhcaption{}}
 \label{fig:budget-margins-32}
\end{figure}

The low-budget gains extend across individual benchmarks. At 5\% retention with 32 frames, SERA leads on ten of eleven benchmarks spanning general, temporal, and long-video understanding; VidCom$^2$ performs better on LVBench. SERA retains 90.5\% of uncompressed accuracy, averaged over benchmark-wise ratios. With 64 frames at the same retention rate, it reaches 57.78\% average accuracy, exceeding the strongest competing method by 2.10 percentage points.

\zhpara{}

\subsection{Generalization across model families and scales}
\zhpara{}
\label{sec:backbone-transfer}
We further evaluate SERA across model families and scales. On LLaVA-OneVision-7B and LLaVA-Video-7B, SERA remains competitive across the evaluated budgets, achieving the highest average accuracy at 15\% and 5\% retention, respectively (Table~\ref{tab:cross-backbone-summary}). With only 5\% of visual tokens retained, it preserves 92.8\% and 92.4\% of the corresponding uncompressed average accuracy. On the larger Qwen3.5-27B, SERA achieves the highest average accuracy at all three evaluated retention rates.

\zhpara{}

\subsection{Inference efficiency}
\zhpara{}
\label{sec:efficiency}
We evaluate SERA's inference efficiency alongside its accuracy on Video-MME against FastVID, VidCom$^2$, and V-CAST, with Full as the uncompressed reference (Table~\ref{tab:efficiency}). All four compression methods operate after visual encoding and before LLM processing. Measurements cover all 2,700 questions using Qwen3-VL-8B with 32 frames, 5\% token retention, and batch size 1. End-to-end latency includes input preparation, visual encoding, compression, and response generation.

\zhpara{}

\begin{table}[!htbp]
\centering\footnotesize
\setlength{\tabcolsep}{2pt}
\renewcommand{\arraystretch}{1.12}
\caption{\textbf{Inference efficiency on Video-MME.} Qwen3-VL-8B, 32 frames, 5\% token retention, batch size 1. Latencies are averaged over 2,700 questions. Total denotes end-to-end latency; Memory denotes peak allocated GPU memory. Best results among compressed methods are bold.\zhcaption{}}
\label{tab:efficiency}
\begin{tabular*}{\columnwidth}{@{\extracolsep{\fill}}lrrrrr@{}}
\toprule
Method & \shortstack{Comp.\\(ms)$\downarrow$} & \shortstack{Prefill\\(ms)$\downarrow$} & \shortstack{Total\\(ms)$\downarrow$} & \shortstack{Memory\\(GB)$\downarrow$} & \shortstack{Acc.\\(\%)$\uparrow$} \\
\midrule
Full & 0.00 & 477.93 & 2765.07 & 22.14 & 65.59 \\
\midrule
FastVID & 22.70 & 65.85 & 2387.26 & \textbf{19.32} & 51.74 \\
VidCom$^2$ & 4.30 & 63.37 & 2301.52 & \textbf{19.32} & 57.22 \\
V-CAST & 7.44 & 67.96 & 2317.19 & \textbf{19.32} & 52.56 \\
\textbf{SERA (Ours)} & \textbf{4.25} & \textbf{63.19} & \textbf{2299.78} & \textbf{19.32} & \textbf{58.44} \\
\bottomrule
\end{tabular*}

\end{table}

SERA reduces prefill and end-to-end latency by 86.8\% and 16.8\%, respectively, relative to the uncompressed model, while lowering peak memory from 22.14 to 19.32\,GB. Compared with VidCom$^2$, it achieves 1.22 percentage points higher accuracy at comparable compression cost (4.25 vs. 4.30\,ms). It also outperforms FastVID and V-CAST in accuracy while requiring less compression time and lower end-to-end latency.

\zhpara{}

\subsection{Balancing state and event fidelity}
\zhpara{}
\label{sec:ablation}
\label{sec:objective-ablation}
We examine whether balancing state and event fidelity improves video token compression. All ablations use Qwen3-VL-8B with 32 frames and 5\% token retention across eleven benchmarks. Table~\ref{tab:ablation-objective-grid} compares state-only and event-only objectives with their normalized mean and minimax combination, each governing representative selection, spatial partitioning, and frame-level allocation.

\zhpara{}

\begin{table}[!htbp]
\centering\footnotesize
\setlength{\tabcolsep}{2pt}
\renewcommand{\arraystretch}{1.12}
\caption{\textbf{Balancing state and event fidelity.} Each objective guides representative selection, spatial partitioning, and frame-level allocation. Qwen3-VL-8B, 32 frames, 5\% token retention. Scores are average accuracy (\%); Overall averages all eleven benchmarks equally. Bold and underline indicate the best and second-best results.\zhcaption{}}
\label{tab:ablation-objective-grid}
\begin{tabular*}{\columnwidth}{@{\extracolsep{\fill}}lrrrr@{}}
\toprule
Criterion & General & Temporal & Long-video & Overall \\
\midrule
State-only: $A$ & \textbf{64.30} & 49.20 & 46.80 & 55.41 \\
Event-only: $E$ & 61.60 & \textbf{52.60} & \underline{48.50} & 55.57 \\
Mean: $(A+E)/2$ & 63.50 & 51.20 & 47.90 & \underline{55.89} \\
\textbf{SERA}: $\max(A,E)$ & \underline{64.11} & \underline{52.29} & \textbf{49.01} & \textbf{56.77} \\
\bottomrule
\end{tabular*}

\end{table}

State-only performs best on General, whereas Event-only leads on Temporal, revealing the complementary strengths of scene content and temporal change. SERA achieves the highest Overall accuracy and improves all three task groups over the mean objective, with an overall gain of 0.88 percentage points. These results support minimizing the larger reconstruction error to balance the two types of evidence under a tight token budget.

\zhpara{}

\subsection{Coupling representation and allocation}
\zhpara{}
\label{sec:coupling-ablation}
The quality of a representative depends on the region it covers, while frame-level allocation determines how finely each frame can be represented. Table~\ref{tab:ablation-coupling-grid} examines whether the joint objective should guide these decisions together. Starting from the State reference, we progressively apply it to representative selection, spatial partitioning, and frame-level allocation.

\zhpara{}

\begin{table}[!htbp]
\centering\footnotesize
\setlength{\tabcolsep}{2pt}
\renewcommand{\arraystretch}{1.14}
\caption{\textbf{Coupling representation and allocation.} The joint objective progressively guides representative selection, spatial partitioning, and frame-level allocation; uniform quotas provide an additional comparison. Qwen3-VL-8B, 32 frames, 5\% token retention. Scores are average accuracy (\%); Overall averages all eleven benchmarks equally. Bold and underline indicate the best and second-best results.\zhcaption{}}
\label{tab:ablation-coupling-grid}
\begin{tabular*}{\columnwidth}{@{\extracolsep{\fill}}lrrrr@{}}
\toprule
Variant & General & Temporal & Long-video & Overall \\
\midrule
State reference & \textbf{64.30} & 49.20 & 46.80 & 55.41 \\
Joint representatives & \underline{64.25} & 49.90 & 47.35 & 55.73 \\
Joint spatial cuts & 64.20 & \underline{50.50} & \underline{47.90} & \underline{56.02} \\
Uniform quotas & 64.15 & 50.10 & 47.20 & 55.70 \\
\midrule
\textbf{SERA} & 64.11 & \textbf{52.29} & \textbf{49.01} & \textbf{56.77} \\
\bottomrule
\end{tabular*}

\end{table}

Joint representative selection improves Overall accuracy, but adapting spatial partitions and frame quotas to the same objective adds a further 1.04 percentage points. SERA also outperforms both uniform and State-based frame quotas, supporting allocation that accounts for the quality of the joint representations. State-based quotas already adapt to video content. This comparison tests the additional value of aligning allocation with the state--event criterion used for representative selection. The gains are concentrated in Temporal and Long-video, with a small decrease on General. Together, these results show the value of aligning what retained tokens represent with where capacity is allocated through a shared reconstruction objective.

\zhpara{}

\begin{figure*}[!t]
 \centering
 \iflatexml
 \includegraphics[width=1.6\textwidth]{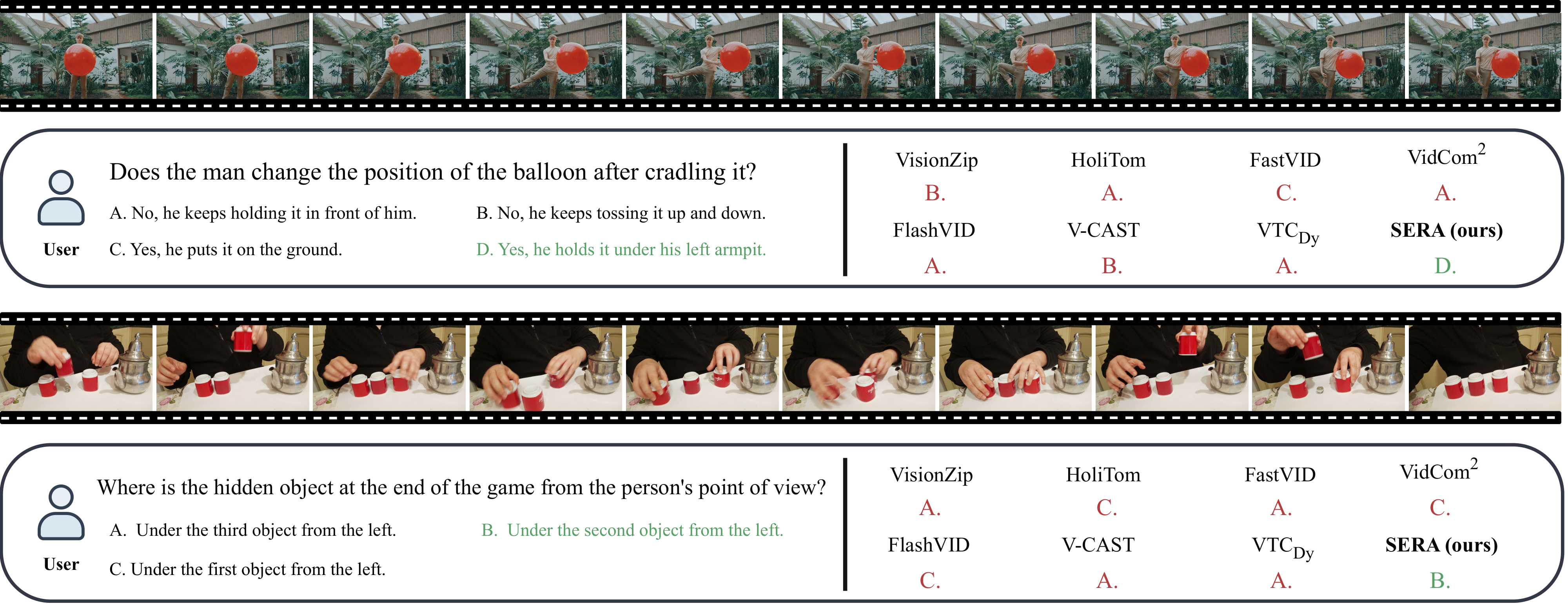}
 \else
 \includegraphics[width=\textwidth]{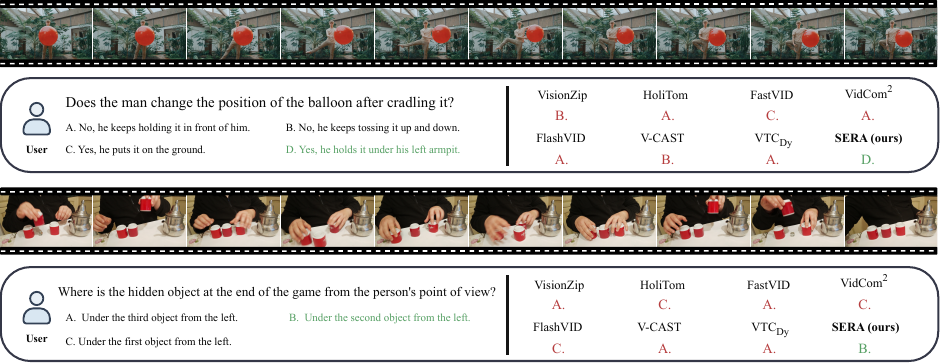}
 \fi
\caption{\textbf{Tracking object state through time.} 32 frames, 5\% retention. Examples from MotionBench (top) and Perception Test (bottom). Each shows video frames, the question and answer choices, and predictions from eight compression methods.\zhcaption{}}
 \label{fig:qualitative}
\end{figure*}

\paragraph{Case studies.}
Figure~\ref{fig:qualitative} illustrates questions that require scene context and temporal change to be understood together. In the MotionBench example, SERA correctly identifies that the man moves the balloon under his left armpit after cradling it, linking the action to the resulting object--body relation. In the Perception Test example, SERA correctly locates the hidden object beneath the second container from the left after the containers move, tracking its association with the covering container. The compared methods answer both questions incorrectly. These examples reflect the motivation behind SERA's joint state--event objective: preserving changes together with the spatial context needed to interpret them.

\zhpara{}

\subsection{Temporal guidance at two scales}
\zhpara{}
\label{sec:anchor-ablation}
Temporal guidance determines where scene references are placed and which changes the reconstruction objective emphasizes. Table~\ref{tab:ablation-anchor-grid} examines these roles separately through anchor placement and event-weighting ablations.

\zhpara{}

\begin{table}[!htbp]
\centering\footnotesize
\setlength{\tabcolsep}{2pt}
\renewcommand{\arraystretch}{1.12}
\caption{\textbf{Anchor placement and event weighting.} The two blocks separately examine anchor placement and event weighting. Qwen3-VL-8B, 32 frames, 5\% token retention. Scores are average accuracy (\%); Overall averages all eleven benchmarks equally. Bold and underline indicate the best and second-best results.\zhcaption{}}
\label{tab:ablation-anchor-grid}
\begin{tabular*}{\columnwidth}{@{\extracolsep{\fill}}lrrrr@{}}
\toprule
Variant & General & Temporal & Long-video & Overall \\
\midrule
\multicolumn{5}{@{}l}{\emph{Anchor placement; P event weights fixed}} \\
Uniform anchors & \textbf{64.20} & 50.30 & 47.40 & 55.83 \\
No plan. curvature & \underline{64.15} & \underline{51.20} & 48.00 & \underline{56.21} \\
\midrule
\multicolumn{5}{@{}l}{\emph{P event weights; I anchors fixed}} \\
Change-only: $s$ & 63.90 & 50.10 & 47.30 & 55.61 \\
No event curv.: $qs$ & 64.00 & 51.10 & \underline{48.10} & 56.15 \\
\midrule
\textbf{SERA} & 64.11 & \textbf{52.29} & \textbf{49.01} & \textbf{56.77} \\
\bottomrule
\end{tabular*}

\end{table}

Content-adaptive anchors improve Overall accuracy over uniform placement, and planning curvature further improves Temporal and Long-video performance. For event weighting, incorporating regional speed and curvature improves all three task groups over change-only weighting, with the largest gain on Temporal. These results support complementary roles for temporal guidance: selecting scene references and emphasizing temporal changes within the shared reconstruction objective.

\zhpara{}

\section{Conclusion}
\zhpara{}
\label{sec:discussion}
We presented SERA, a training-free framework that couples video token representation and allocation through a shared state--event reconstruction objective. This objective balances scene content and temporal change while jointly guiding representative selection, spatial partitioning, and frame-level allocation. Across eleven benchmarks, SERA achieves the highest average accuracy among the compared methods at all evaluated budgets on Qwen3-VL-8B, with strong results across model families and scales and competitive inference efficiency. SERA offers a unified approach to preserving state and event evidence under tight token budgets by aligning capacity allocation with the fidelity of the selected representations.

\zhpara{}

\clearpage
\section*{LLM Usage Statement}OpenAI ChatGPT and Google Gemini were used to obtain reviewer-style feedback and assist with editing and refining author-written text. The authors reviewed and verified all AI-assisted revisions and take full responsibility for the submitted content.

\zhpara{}

{\small
\bibliographystyle{ieeenat_fullname}
\bibliography{research}

\begin{thebibliography}{49}
\providecommand{\natexlab}[1]{#1}
\providecommand{\url}[1]{\texttt{#1}}
\expandafter\ifx\csname urlstyle\endcsname\relax
  \providecommand{\doi}[1]{doi: #1}\else
  \providecommand{\doi}{doi: \begingroup \urlstyle{rm}\Url}\fi

\bibitem[Alvar et~al.(2025)Alvar, Singh, Akbari, and Zhang]{alvar2025divprune}
Saeed~Ranjbar Alvar, Gursimran Singh, Mohammad Akbari, and Yong Zhang.
\newblock {DivPrune: Diversity-based Visual Token Pruning for Large Multimodal Models}.
\newblock In \emph{Proceedings of the IEEE/CVF Conference on Computer Vision and Pattern Recognition}, pages 9392--9401, 2025.

\bibitem[Bai et~al.(2025{\natexlab{a}})Bai, Cai, Chen, Chen, Chen, Cheng, Deng, Ding, Gao, Ge, Ge, Guo, Huang, Huang, Huang, Hui, Jiang, Li, Li, Li, Li, Lin, Lin, Liu, Liu, Liu, Liu, Liu, Liu, Lu, Luo, Lv, Men, Meng, Ren, Ren, Song, Sun, Tang, Tu, Wan, Wang, Wang, Wang, Wang, Xie, Xu, Xu, Xu, Yang, Yang, Yang, Yang, Yu, Zhang, Zhang, Zhang, Zheng, Zhong, Zhou, Zhou, Zhou, Zhu, and Zhu]{bai2025qwen3vl}
Shuai Bai, Yuxuan Cai, Ruizhe Chen, Keqin Chen, Xionghui Chen, Zesen Cheng, Lianghao Deng, Wei Ding, Chang Gao, Chunjiang Ge, Wenbin Ge, Zhifang Guo, Qidong Huang, Jie Huang, Fei Huang, Binyuan Hui, Shutong Jiang, Zhaohai Li, Mingsheng Li, Mei Li, Kaixin Li, Zicheng Lin, Junyang Lin, Xuejing Liu, Jiawei Liu, Chenglong Liu, Yang Liu, Dayiheng Liu, Shixuan Liu, Dunjie Lu, Ruilin Luo, Chenxu Lv, Rui Men, Lingchen Meng, Xuancheng Ren, Xingzhang Ren, Sibo Song, Yuchong Sun, Jun Tang, Jianhong Tu, Jianqiang Wan, Peng Wang, Pengfei Wang, Qiuyue Wang, Yuxuan Wang, Tianbao Xie, Yiheng Xu, Haiyang Xu, Jin Xu, Zhibo Yang, Mingkun Yang, Jianxin Yang, An Yang, Bowen Yu, Fei Zhang, Hang Zhang, Xi Zhang, Bo Zheng, Humen Zhong, Jingren Zhou, Fan Zhou, Jing Zhou, Yuanzhi Zhu, and Ke Zhu.
\newblock {Qwen3-VL} technical report.
\newblock \emph{arXiv preprint arXiv:2511.21631}, 2025{\natexlab{a}}.

\bibitem[Bai et~al.(2025{\natexlab{b}})Bai, Chen, Liu, Wang, Ge, Song, Dang, Wang, Wang, Tang, Zhong, Zhu, Yang, Li, Wan, Wang, Ding, Fu, Xu, Ye, Zhang, Xie, Cheng, Zhang, Yang, Xu, and Lin]{bai2025qwen25vl}
Shuai Bai, Keqin Chen, Xuejing Liu, Jialin Wang, Wenbin Ge, Sibo Song, Kai Dang, Peng Wang, Shijie Wang, Jun Tang, Humen Zhong, Yuanzhi Zhu, Mingkun Yang, Zhaohai Li, Jianqiang Wan, Pengfei Wang, Wei Ding, Zheren Fu, Yiheng Xu, Jiabo Ye, Xi Zhang, Tianbao Xie, Zesen Cheng, Hang Zhang, Zhibo Yang, Haiyang Xu, and Junyang Lin.
\newblock {Qwen2.5-VL Technical Report}.
\newblock \emph{arXiv preprint arXiv:2502.13923}, 2025{\natexlab{b}}.

\bibitem[Chen et~al.(2024)Chen, Zhao, Liu, Bai, Lin, Zhou, and Chang]{chen2024fastv}
Liang Chen, Haozhe Zhao, Tianyu Liu, Shuai Bai, Junyang Lin, Chang Zhou, and Baobao Chang.
\newblock An image is worth 1/2 tokens after layer 2: Plug-and-play inference acceleration for large vision-language models.
\newblock In \emph{European Conference on Computer Vision}, pages 19--35, 2024.

\bibitem[Cheng et~al.(2024)Cheng, Leng, Zhang, Xin, Li, Chen, Zhu, Zhang, Luo, Zhao, and Bing]{cheng2024videollama2}
Zesen Cheng, Sicong Leng, Hang Zhang, Yifei Xin, Xin Li, Guanzheng Chen, Yongxin Zhu, Wenqi Zhang, Ziyang Luo, Deli Zhao, and Lidong Bing.
\newblock {VideoLLaMA 2: Advancing Spatial-Temporal Modeling and Audio Understanding in Video-LLMs}.
\newblock \emph{arXiv preprint arXiv:2406.07476}, 2024.

\bibitem[Cho et~al.(2026)Cho, Lee, Hayat, Hwang, Porikli, and Choi]{cho2026floc}
Janghoon Cho, Jungsoo Lee, Munawar Hayat, Kyuwoong Hwang, Fatih Porikli, and Sungha Choi.
\newblock {FLoC}: Facility location-based efficient visual token compression for long video understanding.
\newblock In \emph{International Conference on Learning Representations}, 2026.

\bibitem[Dhouib et~al.(2025)Dhouib, Buscaldi, Vanier, and Shabou]{dhouib2025pact}
Mohamed Dhouib, Davide Buscaldi, Sonia Vanier, and Aymen Shabou.
\newblock {PACT: Pruning and Clustering-Based Token Reduction for Faster Visual Language Models}.
\newblock In \emph{Proceedings of the IEEE/CVF Conference on Computer Vision and Pattern Recognition}, pages 14582--14592, 2025.

\bibitem[Duan et~al.(2026)Duan, Fu, and Wang]{duan2026novacov}
Moxu Duan, Jingwen Fu, and Yuwang Wang.
\newblock Think in sets for streaming video token compression.
\newblock \emph{arXiv preprint arXiv:2608.01169}, 2026.

\bibitem[Fan et~al.(2026)Fan, Chen, Xing, Li, Jiang, and Tian]{fan2026flashvid}
Ziyang Fan, Keyu Chen, Ruilong Xing, Yulin Li, Li Jiang, and Zhuotao Tian.
\newblock {FlashVID}: Efficient video large language models via training-free tree-based spatiotemporal token merging.
\newblock In \emph{International Conference on Learning Representations}, 2026.

\bibitem[Fang et~al.(2026)Fang, Chen, You, Peng, Zhou, and Ji]{fang2026vtc}
Chenxin Fang, Tao Chen, JunChao You, Jun Peng, Yiyi Zhou, and Rongrong Ji.
\newblock Visual token coding for video multimodal large language models.
\newblock \emph{arXiv preprint arXiv:2608.28008}, 2026.

\bibitem[Feng et~al.(2026)Feng, Wang, Liu, and Liu]{feng2026freres}
Yigui Feng, Qinglin Wang, Yang Liu, and Jie Liu.
\newblock {Fre-Res}: Frequency-residual video token compression for efficient video {MLLMs}.
\newblock \emph{arXiv preprint arXiv:2605.16366}, 2026.

\bibitem[Fu et~al.(2025{\natexlab{a}})Fu, Dai, Luo, Li, Ren, Zhang, Wang, Zhou, Shen, Zhang, Chen, Li, Lin, Zhao, Li, Xu, Zheng, Chen, Shan, He, and Sun]{fu2025videomme}
Chaoyou Fu, Yuhan Dai, Yongdong Luo, Lei Li, Shuhuai Ren, Renrui Zhang, Zihan Wang, Chenyu Zhou, Yunhang Shen, Mengdan Zhang, Peixian Chen, Yanwei Li, Shaohui Lin, Sirui Zhao, Ke Li, Tong Xu, Xiawu Zheng, Enhong Chen, Caifeng Shan, Ran He, and Xing Sun.
\newblock Video-mme: The first-ever comprehensive evaluation benchmark of multi-modal llms in video analysis.
\newblock In \emph{Proceedings of the IEEE/CVF Conference on Computer Vision and Pattern Recognition (CVPR)}, pages 24108--24118, 2025{\natexlab{a}}.

\bibitem[Fu et~al.(2025{\natexlab{b}})Fu, Liu, Han, Dai, Yan, Yang, Ning, and Wang]{fu2025framefusion}
Tianyu Fu, Tengxuan Liu, Qinghao Han, Guohao Dai, Shengen Yan, Huazhong Yang, Xuefei Ning, and Yu Wang.
\newblock {FrameFusion}: Combining similarity and importance for video token reduction on large vision language models.
\newblock In \emph{Proceedings of the IEEE/CVF International Conference on Computer Vision}, pages 22654--22663, 2025{\natexlab{b}}.

\bibitem[Hong et~al.(2025)Hong, Cheng, Yang, Wang, Wang, Gu, Huang, Dong, and Tang]{hong2025motionbench}
Wenyi Hong, Yean Cheng, Zhuoyi Yang, Weihan Wang, Lefan Wang, Xiaotao Gu, Shiyu Huang, Yuxiao Dong, and Jie Tang.
\newblock {MotionBench}: Benchmarking and improving fine-grained video motion understanding for vision language models.
\newblock In \emph{Proceedings of the IEEE/CVF Conference on Computer Vision and Pattern Recognition}, pages 8450--8460, 2025.

\bibitem[Huang et~al.(2025)Huang, Zhou, and Han]{huang2025prunevid}
Xiaohu Huang, Hao Zhou, and Kai Han.
\newblock {PruneVid: Visual Token Pruning for Efficient Video Large Language Models}.
\newblock In \emph{Findings of the Association for Computational Linguistics: ACL 2025}, pages 19959--19973, 2025.

\bibitem[Hyun et~al.(2025)Hyun, Hwang, Han, Kim, Lee, Wee, Lee, Kim, and Shim]{hyun2025sttm}
Jeongseok Hyun, Sukjun Hwang, Su~Ho Han, Taeoh Kim, Inwoong Lee, Dongyoon Wee, Joon-Young Lee, Seon~Joo Kim, and Minho Shim.
\newblock {Multi-Granular Spatio-Temporal Token Merging for Training-Free Acceleration of Video LLMs}.
\newblock In \emph{Proceedings of the IEEE/CVF International Conference on Computer Vision}, pages 23990--24000, 2025.

\bibitem[Jin et~al.(2024)Jin, Takanobu, Zhang, Cao, and Yuan]{jin2024chatunivi}
Peng Jin, Ryuichi Takanobu, Wancai Zhang, Xiaochun Cao, and Li Yuan.
\newblock {Chat-UniVi: Unified Visual Representation Empowers Large Language Models with Image and Video Understanding}.
\newblock In \emph{Proceedings of the IEEE/CVF Conference on Computer Vision and Pattern Recognition}, pages 13700--13710, 2024.

\bibitem[Ju et~al.(2026)Ju, Song, Chen, Zhang, Wu, Chang, Wang, Zhou, and Ji]{ju2026forestprune}
Shaobo Ju, Baiyang Song, Tao Chen, Jiapeng Zhang, Qiong Wu, Chao Chang, Huaixi Wang, Yiyi Zhou, and Rongrong Ji.
\newblock {ForestPrune: High-ratio Visual Token Compression for Video Multimodal Large Language Models Via Spatial-Temporal Forest Modeling}.
\newblock In \emph{Findings of the IEEE/CVF Conference on Computer Vision and Pattern Recognition}, pages 8326--8336, 2026.

\bibitem[Li et~al.(2025)Li, Zhang, Guo, Zhang, Li, Zhang, Zhang, Zhang, Li, Liu, and Li]{li2025llavaonevision}
Bo Li, Yuanhan Zhang, Dong Guo, Renrui Zhang, Feng Li, Hao Zhang, Kaichen Zhang, Peiyuan Zhang, Yanwei Li, Ziwei Liu, and Chunyuan Li.
\newblock {LLaVA-OneVision}: Easy visual task transfer.
\newblock \emph{Transactions on Machine Learning Research}, 2025.

\bibitem[Li et~al.(2024)Li, Wang, He, Li, Wang, Liu, Wang, Xu, Chen, Luo, Wang, and Qiao]{li2024mvbench}
Kunchang Li, Yali Wang, Yinan He, Yizhuo Li, Yi Wang, Yi Liu, Zun Wang, Jilan Xu, Guo Chen, Ping Luo, Limin Wang, and Yu Qiao.
\newblock {MVBench}: A comprehensive multi-modal video understanding benchmark.
\newblock In \emph{Proceedings of the IEEE/CVF Conference on Computer Vision and Pattern Recognition}, pages 22195--22206, 2024.

\bibitem[Lin et~al.(2024)Lin, Ye, Zhu, Cui, Ning, Jin, and Yuan]{lin2024videollava}
Bin Lin, Yang Ye, Bin Zhu, Jiaxi Cui, Munan Ning, Peng Jin, and Li Yuan.
\newblock {Video-LLaVA: Learning United Visual Representation by Alignment Before Projection}.
\newblock In \emph{Proceedings of the 2024 Conference on Empirical Methods in Natural Language Processing}, pages 5971--5984, 2024.

\bibitem[Lin et~al.(2026)Lin, Liu, Wang, Ma, Li, Wen, and Ren]{lin2026vcast}
Xinying Lin, Xuyang Liu, Yiyu Wang, Teng Ma, Jiasheng Li, Zichen Wen, and Wenqi Ren.
\newblock {V-CAST}: Video curvature-aware spatio-temporal pruning for efficient video large language models.
\newblock \emph{arXiv preprint arXiv:2603.27650}, 2026.

\bibitem[Liu et~al.(2025{\natexlab{a}})Liu, Wang, Ma, and Zhang]{liu2025vidcom}
Xuyang Liu, Yiyu Wang, Junpeng Ma, and Linfeng Zhang.
\newblock Video compression commander: Plug-and-play inference acceleration for video large language models.
\newblock In \emph{Proceedings of the 2025 Conference on Empirical Methods in Natural Language Processing}, pages 1910--1924, 2025{\natexlab{a}}.

\bibitem[Liu et~al.(2024)Liu, Li, Liu, Wang, Ren, Li, Chen, Sun, and Hou]{liu2024tempcompass}
Yuanxin Liu, Shicheng Li, Yi Liu, Yuxiang Wang, Shuhuai Ren, Lei Li, Sishuo Chen, Xu Sun, and Lu Hou.
\newblock {TempCompass}: Do video {LLMs} really understand videos?
\newblock In \emph{Findings of the Association for Computational Linguistics: ACL 2024}, pages 8731--8772, 2024.

\bibitem[Liu et~al.(2025{\natexlab{b}})Liu, Sun, Lin, Zhang, Zhang, Yin, Wang, Li, and Chen]{liu2025kvtp}
Yudong Liu, Jingwei Sun, Yueqian Lin, Jianyi Zhang, Jingyang Zhang, Ming Yin, Qinsi Wang, Hai Li, and Yiran Chen.
\newblock {Keyframe-oriented Vision Token Pruning: Enhancing Efficiency of Large Vision Language Models on Long-Form Video Processing}.
\newblock In \emph{Proceedings of the IEEE/CVF International Conference on Computer Vision}, pages 20802--20811, 2025{\natexlab{b}}.

\bibitem[Maaz et~al.(2024)Maaz, Rasheed, Khan, and Khan]{maaz2024videochatgpt}
Muhammad Maaz, Hanoona Rasheed, Salman Khan, and Fahad Khan.
\newblock {Video-ChatGPT: Towards Detailed Video Understanding via Large Vision and Language Models}.
\newblock In \emph{Proceedings of the 62nd Annual Meeting of the Association for Computational Linguistics (Volume 1: Long Papers)}, pages 12585--12602, 2024.

\bibitem[Mangalam et~al.(2023)Mangalam, Akshulakov, and Malik]{mangalam2023egoschema}
Karttikeya Mangalam, Raiymbek Akshulakov, and Jitendra Malik.
\newblock {EgoSchema}: A diagnostic benchmark for very long-form video language understanding.
\newblock In \emph{Advances in Neural Information Processing Systems}, pages 46212--46244, 2023.

\bibitem[P{\u a}tr{\u a}ucean et~al.(2023)P{\u a}tr{\u a}ucean, Smaira, Gupta, Recasens, Markeeva, Banarse, Koppula, Heyward, Malinowski, Yang, Doersch, Matejovicova, Sulsky, Miech, Frechette, Klimczak, Koster, Zhang, Winkler, Aytar, Osindero, Damen, Zisserman, and Carreira]{patraucean2023perception}
Viorica P{\u a}tr{\u a}ucean, Lucas Smaira, Ankush Gupta, Adri{\`a} Recasens, Larisa Markeeva, Dylan Banarse, Skanda Koppula, Joseph Heyward, Mateusz Malinowski, Yi Yang, Carl Doersch, Tatiana Matejovicova, Yury Sulsky, Antoine Miech, Alex Frechette, Hanna Klimczak, Raphael Koster, Junlin Zhang, Stephanie Winkler, Yusuf Aytar, Simon Osindero, Dima Damen, Andrew Zisserman, and Jo{\~a}o Carreira.
\newblock Perception test: A diagnostic benchmark for multimodal video models.
\newblock In \emph{Advances in Neural Information Processing Systems}, pages 42748--42761, 2023.

\bibitem[{Qwen Team}(2026)]{qwen2026qwen35}
{Qwen Team}.
\newblock {Qwen3.5}: Towards native multimodal agents.
\newblock \url{https://qwen.ai/blog?id=qwen3.5}, 2026.

\bibitem[Sarkar et~al.(2026)Sarkar, Pautrat, Miksik, Pollefeys, Armeni, Rad, and Dusmanu]{sarkar2026cope}
Sayan~Deb Sarkar, R{\'e}mi Pautrat, Ondrej Miksik, Marc Pollefeys, Iro Armeni, Mahdi Rad, and Mihai Dusmanu.
\newblock {CoPE-VideoLM: Leveraging Codec Primitives For Efficient Video Language Modeling}.
\newblock \emph{arXiv preprint arXiv:2602.13191}, 2026.

\bibitem[Shang et~al.(2025)Shang, Cai, Xu, Lee, and Yan]{shang2025prumerge}
Yuzhang Shang, Mu Cai, Bingxin Xu, Yong~Jae Lee, and Yan Yan.
\newblock {LLaVA-PruMerge: Adaptive Token Reduction for Efficient Large Multimodal Models}.
\newblock In \emph{Proceedings of the IEEE/CVF International Conference on Computer Vision}, pages 22857--22867, 2025.

\bibitem[Shangguan et~al.(2025)Shangguan, Li, Ding, Zheng, Zhao, Fitzgerald, and Cohan]{shangguan2025tomato}
Ziyao Shangguan, Chuhan Li, Yuxuan Ding, Yanan Zheng, Yilun Zhao, Tesca Fitzgerald, and Arman Cohan.
\newblock {TOMATO}: Assessing visual temporal reasoning capabilities in multimodal foundation models.
\newblock In \emph{International Conference on Learning Representations}, 2025.

\bibitem[Shao et~al.(2025)Shao, Tao, Qin, You, Sui, and Wang]{shao2025holitom}
Kele Shao, Keda Tao, Can Qin, Haoxuan You, Yang Sui, and Huan Wang.
\newblock {HoliTom}: Holistic token merging for fast video large language models.
\newblock In \emph{Advances in Neural Information Processing Systems}, pages 135547--135570, 2025.

\bibitem[Shen et~al.(2025)Shen, Gong, He, Zhang, Liu, Zhao, and Ding]{shen2025fastvid}
Leqi Shen, Guoqiang Gong, Tao He, Yifeng Zhang, Pengzhang Liu, Sicheng Zhao, and Guiguang Ding.
\newblock {FastVID}: Dynamic density pruning for fast video large language models.
\newblock In \emph{Advances in Neural Information Processing Systems}, pages 123553--123581, 2025.

\bibitem[Sheng et~al.(2026)Sheng, Liu, and Chen]{sheng2026codec}
Xihua Sheng, Ruijie Liu, and Chang~Wen Chen.
\newblock Video codec-guided training-free token compression for video large language models.
\newblock \emph{arXiv preprint arXiv:2610.12959}, 2026.

\bibitem[Tao et~al.(2025)Tao, Qin, You, Sui, and Wang]{tao2025dycoke}
Keda Tao, Can Qin, Haoxuan You, Yang Sui, and Huan Wang.
\newblock {DyCoke: Dynamic Compression of Tokens for Fast Video Large Language Models}.
\newblock In \emph{Proceedings of the IEEE/CVF Conference on Computer Vision and Pattern Recognition}, pages 18992--19001, 2025.

\bibitem[Wang et~al.(2025{\natexlab{a}})Wang, Chen, Kersting, Tresp, and Ma]{wang2025metok}
Mengyue Wang, Shuo Chen, Kristian Kersting, Volker Tresp, and Yunpu Ma.
\newblock {METok}: Multi-stage event-based token compression for efficient long video understanding.
\newblock In \emph{Proceedings of the 2025 Conference on Empirical Methods in Natural Language Processing}, pages 18870--18884, 2025{\natexlab{a}}.

\bibitem[Wang et~al.(2025{\natexlab{b}})Wang, He, Hong, Cheng, Zhang, Qi, Ding, Gu, Huang, Xu, Dong, and Tang]{wang2025lvbench}
Weihan Wang, Zehai He, Wenyi Hong, Yean Cheng, Xiaohan Zhang, Ji Qi, Ming Ding, Xiaotao Gu, Shiyu Huang, Bin Xu, Yuxiao Dong, and Jie Tang.
\newblock {LVBench}: An extreme long video understanding benchmark.
\newblock In \emph{Proceedings of the IEEE/CVF International Conference on Computer Vision}, pages 22958--22967, 2025{\natexlab{b}}.

\bibitem[Wu et~al.(2024)Wu, Li, Chen, and Li]{wu2024longvideobench}
Haoning Wu, Dongxu Li, Bei Chen, and Junnan Li.
\newblock {LongVideoBench}: A benchmark for long-context interleaved video-language understanding.
\newblock In \emph{Advances in Neural Information Processing Systems}, pages 28828--28857, 2024.

\bibitem[Xiao et~al.(2021)Xiao, Shang, Yao, and Chua]{xiao2021nextqa}
Junbin Xiao, Xindi Shang, Angela Yao, and Tat-Seng Chua.
\newblock {NExT-QA}: Next phase of question-answering to explaining temporal actions.
\newblock In \emph{Proceedings of the IEEE/CVF Conference on Computer Vision and Pattern Recognition}, pages 9777--9786, 2021.

\bibitem[Xing et~al.(2025)Xing, Huang, Dong, Lu, Zhang, Zang, Cao, He, Wang, Wu, and Lin]{xing2025vico}
Long Xing, Qidong Huang, Xiaoyi Dong, Jiajie Lu, Pan Zhang, Yuhang Zang, Yuhang Cao, Conghui He, Jiaqi Wang, Feng Wu, and Dahua Lin.
\newblock {Conical Visual Concentration for Efficient Large Vision-Language Models}.
\newblock In \emph{Proceedings of the IEEE/CVF Conference on Computer Vision and Pattern Recognition}, pages 14593--14603, 2025.

\bibitem[Yang et~al.(2025{\natexlab{a}})Yang, Sui, Xiao, Huang, Gong, Li, Yan, Bai, Sadayappan, Hu, and Yuan]{yang2025topv}
Cheng Yang, Yang Sui, Jinqi Xiao, Lingyi Huang, Yu Gong, Chendi Li, Jinghua Yan, Yu Bai, Ponnuswamy Sadayappan, Xia Hu, and Bo Yuan.
\newblock {TopV: Compatible Token Pruning with Inference Time Optimization for Fast and Low-Memory Multimodal Vision Language Model}.
\newblock In \emph{Proceedings of the IEEE/CVF Conference on Computer Vision and Pattern Recognition}, pages 19803--19813, 2025{\natexlab{a}}.

\bibitem[Yang et~al.(2025{\natexlab{b}})Yang, Shen, Cai, Chen, Yang, Gao, Zhang, and Li]{yang2025libra}
Longrong Yang, Dong Shen, Chaoxiang Cai, Kaibing Chen, Fan Yang, Tingting Gao, Di Zhang, and Xi Li.
\newblock {Libra-Merging: Importance-redundancy and Pruning-merging Trade-off for Acceleration Plug-in in Large Vision-Language Model}.
\newblock In \emph{Proceedings of the IEEE/CVF Conference on Computer Vision and Pattern Recognition}, pages 9402--9412, 2025{\natexlab{b}}.

\bibitem[Yang et~al.(2025{\natexlab{c}})Yang, Chen, Tian, Wang, Li, Yu, and Jia]{yang2025visionzip}
Senqiao Yang, Yukang Chen, Zhuotao Tian, Chengyao Wang, Jingyao Li, Bei Yu, and Jiaya Jia.
\newblock {VisionZip}: Longer is better but not necessary in vision language models.
\newblock In \emph{Proceedings of the IEEE/CVF Conference on Computer Vision and Pattern Recognition}, pages 19792--19802, 2025{\natexlab{c}}.

\bibitem[Yashima et~al.(2026)Yashima, Kurita, Oda, and Sugiura]{yashima2026remora}
Daichi Yashima, Shuhei Kurita, Yusuke Oda, and Komei Sugiura.
\newblock {ReMoRa: Multimodal Large Language Model based on Refined Motion Representation for Long-Video Understanding}.
\newblock In \emph{Proceedings of the IEEE/CVF Conference on Computer Vision and Pattern Recognition}, pages 31845--31855, 2026.

\bibitem[Ye et~al.(2025)Ye, Gan, Ge, Zhang, and Tang]{ye2025atpllava}
Xubing Ye, Yukang Gan, Yixiao Ge, Xiao-Ping Zhang, and Yansong Tang.
\newblock {ATP-LLaVA: Adaptive Token Pruning for Large Vision Language Models}.
\newblock In \emph{Proceedings of the IEEE/CVF Conference on Computer Vision and Pattern Recognition}, pages 24972--24982, 2025.

\bibitem[Zhang et~al.(2025{\natexlab{a}})Zhang, Fan, Ma, Zheng, Huang, Cheng, Gudovskiy, Okuno, Nakata, Keutzer, and Zhang]{zhang2025sparsevlm}
Yuan Zhang, Chun-Kai Fan, Junpeng Ma, Wenzhao Zheng, Tao Huang, Kuan Cheng, Denis~A Gudovskiy, Tomoyuki Okuno, Yohei Nakata, Kurt Keutzer, and Shanghang Zhang.
\newblock {SparseVLM: Visual Token Sparsification for Efficient Vision-Language Model Inference}.
\newblock In \emph{Proceedings of the 42nd International Conference on Machine Learning}, pages 74840--74857, 2025{\natexlab{a}}.

\bibitem[Zhang et~al.(2025{\natexlab{b}})Zhang, Wu, Li, Li, Ma, Liu, and Li]{zhang2025llavavideo}
Yuanhan Zhang, Jinming Wu, Wei Li, Bo Li, Zejun Ma, Ziwei Liu, and Chunyuan Li.
\newblock {LLaVA-Video}: Video instruction tuning with synthetic data.
\newblock \emph{Transactions on Machine Learning Research}, 2025{\natexlab{b}}.

\bibitem[Zhou et~al.(2025)Zhou, Shu, Zhao, Wu, Liang, Xiao, Qin, Yang, Xiong, Zhang, Huang, and Liu]{zhou2025mlvu}
Junjie Zhou, Yan Shu, Bo Zhao, Boya Wu, Zhengyang Liang, Shitao Xiao, Minghao Qin, Xi Yang, Yongping Xiong, Bo Zhang, Tiejun Huang, and Zheng Liu.
\newblock {MLVU}: Benchmarking multi-task long video understanding.
\newblock In \emph{Proceedings of the IEEE/CVF Conference on Computer Vision and Pattern Recognition}, pages 13691--13701, 2025.

\end{thebibliography}
}
\clearpage
\appendix
\section*{Supplementary material}
\zhpara{}
This supplement expands the method formulation (Sec.~\ref{sec:implementation}), evaluation protocol (Sec.~\ref{sec:evaluation-details}), benchmark results (Sec.~\ref{sec:extended-results}), ablation design (Sec.~\ref{sec:controlled-analysis}), and qualitative evidence and limitations (Sec.~\ref{sec:qualitative-limits}).
\zhpara{}

\section{Method details}
\zhpara{}
\label{sec:implementation}
This section details temporal guidance and anchor selection, regional reconstruction costs, and shared-budget allocation.
\zhpara{}

\subsection{Temporal change field}
\zhpara{}
\label{sec:temporal-details}
The temporal field combines regional motion in feature space with local feature change. We partition the spatial grid into at most $4\times4$ coarse regions $R$, each with a normalized feature trajectory

\zhpara{}
\begin{equation}
 z_{t,R}=\operatorname{normalize}\!\left(
 \frac{1}{|R|}\sum_{i\in R}f_{t,i}\right).
 \label{eq:trajectory}
\end{equation}
For consecutive encoded steps $a,b,c$, let $\tau_t$ denote the mean sampling time of the RGB frames in encoded step $t$. The adjacent velocities are
\zhpara{}
\begin{equation}
 v^-_{b,R}=\frac{z_{b,R}-z_{a,R}}{\tau_b-\tau_a},
 \qquad
 v^+_{b,R}=\frac{z_{c,R}-z_{b,R}}{\tau_c-\tau_b}.
 \label{eq:velocity}
\end{equation}
The turning proxy and regional speed are

\zhpara{}
\begin{align}
 \kappa_{b,R}&=1-\operatorname{clip}\!\left(
 \frac{\langle v^-_{b,R},v^+_{b,R}\rangle}
 {\|v^-_{b,R}\|_2\|v^+_{b,R}\|_2},-1,1\right),\nonumber\\
 q_{b,R}&=\sqrt{\|v^-_{b,R}\|_2\|v^+_{b,R}\|_2}.
 \label{eq:turning}
\end{align}
For nonzero velocities, $\kappa_{b,R}=1-\cos\theta_{b,R}$, where $\theta$ is the angle between incoming and outgoing directions. Straight trajectories and steps with zero incoming or outgoing velocity receive zero turning weight.
\zhpara{}

For each spatial token $i\in R$, raw-feature change speed is

\zhpara{}
\begin{equation}
 s_{b,i}=\frac12\left(
 \frac{\|f_{b,i}-f_{a,i}\|_2}{\tau_b-\tau_a}
 +\frac{\|f_{c,i}-f_{b,i}\|_2}{\tau_c-\tau_b}
 \right).
 \label{eq:changespeed}
\end{equation}
The product $w_{t,i}=\kappa_{t,R}q_{t,R}s_{t,i}$ emphasizes local changes that coincide with regional speed and turning. These weights guide both anchor placement and P-frame event reconstruction. Endpoints have zero weight because the field uses both temporal neighbors.

\zhpara{}

\subsection{Budget-aware anchor selection}
\zhpara{}
\label{sec:anchor-search}
Anchor selection balances scene references against the capacity available to the rest of the video. Candidate anchor sets are evaluated by the temporal weight omitted after compression under the total budget $K$. For unit-normalized features $x_{t,i}$, the planning fields are
\zhpara{}
\begin{equation}
 g^I_{t,i}=x_{t,i},\qquad
 g^P_{t,i}=x_{t,i}-x_{t-1,i},
 \label{eq:gatefields}
\end{equation}
with $g^P_{1,i}=0$. Given a role $m\in\{I,P\}$, the planning cost of region $C$ is

\zhpara{}
\begin{equation}
 e^m_t(C)=\sum_{i\in C}
 \|g^m_{t,i}-\bar g^m_t(C)\|_2^2.
 \label{eq:gatecost}
\end{equation}
For each planning region, the representative is the original token nearest the regional mean in its planning field. Given an anchor set $\mathcal I$, a whole-video tree allocation assigns the budget $K$ across I and P steps, producing the retained-token mask $M(\mathcal I)$.
\zhpara{}

The first step initializes the anchor set, $\mathcal I_0=\{1\}$. Candidate locations are identified from the omitted temporal weight

\zhpara{}
\begin{equation}
 d_t=\sum_i w_{t,i}[1-M(\mathcal I_0)_{t,i}].
 \label{eq:shortlist}
\end{equation}
The candidate set contains the noninitial step with the largest positive $d_t$ in each block of eight encoded steps.
\zhpara{}

The anchor objective is the total omitted temporal weight:
\zhpara{}
\begin{equation}
 L(\mathcal I)=\sum_{t,i}w_{t,i}[1-M(\mathcal I)_{t,i}].
 \label{eq:gateloss}
\end{equation}
A greedy search adds the candidate that most reduces omitted temporal weight until no further improvement is obtained. Each candidate is evaluated with its own whole-video allocation, so its benefit accounts for the capacity consumed by the added anchor.
\zhpara{}

The selected I-region cuts $\mathcal C_t^I$ define the retained anchor tokens:

\zhpara{}
\begin{equation}
 \mathcal S_I=\bigcup_{t\in\mathcal I}
 \{(t,j_t^I(C)):C\in\mathcal C_t^I\}.
\end{equation}

\subsection{Efficient evaluation of representative costs}
\zhpara{}
\label{sec:cost-details}
Regional statistics allow all representative candidates to be scored without repeating the sum over tokens for each candidate. For nonnegative weights $a_i$ with mass $m=\sum_{i\in C}a_i>0$, let $\mu=\sum_{i\in C}a_i x_i/m$. The weighted variance identity

\zhpara{}
\begin{equation}
 \sum_{i\in C}a_i\|x_i-x_j\|_2^2
 =
 \sum_{i\in C}a_i\|x_i-\mu\|_2^2
 +m\|x_j-\mu\|_2^2
 \label{eq:variance}
\end{equation}
separates a shared regional term from the candidate-dependent distance to $\mu$. Unit weights recover the state numerator, and temporal weights recover the event numerator; both retain the whole-P-stream normalizers in Eqs.~\eqref{eq:state} and~\eqref{eq:event}. Thus regional means accelerate scoring while the output remains the selected original feature $f_{t,j_t^*(C)}$.

\zhpara{}

\subsection{Optimization under an integer token budget}
\zhpara{}
\label{sec:solver-details}
The solver in Sec.~\ref{sec:tree} uses penalty search and cut refinement to approximately minimize the reconstruction objective under the shared integer budget.
\zhpara{}

A covering cut requires at least one representative per P step. Accordingly, the covering formulation applies when
$|\mathcal P|\leq K_P\leq|\mathcal P|N$. When $K_P<|\mathcal P|$, only a subset of P steps can receive representatives; per-step coverage is relaxed to preserve the fixed video budget.

\zhpara{}

\subsection{Properties of the state--event criterion}
\zhpara{}
\paragraph{Scale invariance and reduction to State.} The event error is invariant to positive rescaling of all temporal weights because its numerator and normalizer scale together. Uniform positive weights give $E=A$; zero total weight gives $E=0$. In both cases, Joint reduces to State.
\zhpara{}

\paragraph{Representative constraints across scales.} Each child region selects its own original-token representative. A parent representative may lie outside one child, so a finer partition changes both spatial support and the available candidates. Its summed reconstruction cost need not decrease, making representative-aware evaluation necessary at each scale.
\zhpara{}

\paragraph{Balance within regions.} Applying the maximum within each region prevents state and event errors from compensating across regions. For selected leaves indexed by $q$, the aggregate cost bounds both reconstruction errors:

\zhpara{}
\begin{equation}
 \max\!\left\{\sum_q A_q,\sum_q E_q\right\}
 \leq \sum_q\max\{A_q,E_q\}.
 \label{eq:localglobal}
\end{equation}
The regional maximum penalizes an imbalance where it occurs, even when errors from other regions would offset it in the aggregate.

\zhpara{}

\section{Evaluation protocol}
\zhpara{}
\label{sec:evaluation-details}
\subsection{Benchmarks and aggregation}
\zhpara{}
\label{sec:benchmark-manifests}
Table~\ref{tab:benchmark-protocol} summarizes the eleven benchmarks and their scoring rules. EgoSchema uses the 500-question labeled subset, and TempCompass uses multiple-choice questions.
\zhpara{}

\begin{table}[!htbp]
\centering\small
\setlength{\tabcolsep}{4pt}
\caption{\textbf{Benchmarks and evaluation metrics.} Task macro equally averages the 20 MVBench or seven MLVU task accuracies. Accuracy weights questions equally.\zhcaption{}}
\label{tab:benchmark-protocol}
\begin{tabular*}{\columnwidth}{@{\extracolsep{\fill}}lrl@{}}
\toprule
Benchmark & Questions & Metric \\
\midrule
\multicolumn{3}{l}{\textit{General}}\\
Video-MME & 2,700 & Accuracy\\
MVBench & 4,000 & Task macro\\
NExT-QA & 8,564 & Accuracy\\
Perception Test & 19,140 & Accuracy\\
EgoSchema & 500 & Accuracy\\
\midrule
\multicolumn{3}{l}{\textit{Temporal}}\\
TempCompass & 1,580 & Accuracy\\
MotionBench & 4,018 & Accuracy\\
TOMATO & 1,484 & Accuracy\\
\midrule
\multicolumn{3}{l}{\textit{Long-video}}\\
MLVU & 2,174 & Task macro\\
LongVideoBench & 1,337 & Accuracy\\
LVBench & 1,549 & Accuracy\\
\bottomrule
\end{tabular*}

\end{table}

General, Temporal, and Long-video scores average the benchmarks within each group. Overall averages all eleven benchmarks equally, giving $(5G+3T+3L)/11$ for group means $G$, $T$, and $L$. Full denotes the uncompressed model with the same backbone and frame cap. Invalid answers are scored as incorrect.
\zhpara{}

\subsection{Backbone integration and token budgets}
\zhpara{}
For SERA, the frame setting caps the number of sampled RGB frames. Selected tokens retain their original features and multimodal positions. For Qwen3-VL-8B, the same indices select the final visual features and all three DeepStack streams; Qwen3.5-27B likewise retains the selected features and multimodal rotary positions.
\zhpara{}

For SERA, the retention rate is $r=K/(TN)$, where $K$ is the number of retained visual tokens and $TN$ is the encoded visual-token count before compression. Special tokens, grid newlines, and text are excluded from this count.
\zhpara{}

For accuracy comparisons, the shared budget $K$ is measured after each method's final compression stage, including intra-LLM compression in HoliTom and FlashVID. $\mathrm{VTC}_{Dy}$ retains its dynamic-resolution input processing and is compared at the same final token budget. Matching $K$ controls the final number of retained visual tokens; input grids and token counts in earlier LLM layers may differ across methods.
\zhpara{}

\section{Detailed Benchmark Results}
\zhpara{}
\label{sec:extended-results}
\label{sec:qwen-results}
Table~\ref{tab:matrix32} provides the 32-frame Qwen3-VL-8B results at 30\%, 20\%, 12.5\%, and 10\% retention, complementing the 25\%, 15\%, and 5\% results in Table~\ref{tab:qwen-main-32}. All results use the eleven benchmarks and scoring rules in Sec.~\ref{sec:evaluation-details}.
\zhpara{}

\begin{table*}[!t]
\centering\scriptsize
\setlength{\tabcolsep}{2.2pt}
\renewcommand{\arraystretch}{1.04}

\caption{\textbf{Additional token budgets with 32 frames.} Qwen3-VL-8B; accuracy (\%). Rates denote visual-token retention; Full is uncompressed. Avg. averages all eleven benchmarks equally. Bold and underline mark the best and second-best compressed scores at each rate.\zhcaption{}}
\label{tab:matrix32}
\resizebox{\textwidth}{!}{%
\begin{tabular}{@{}llrrrrrrrrrrrr@{}}
\toprule
& & \multicolumn{5}{c}{General} & \multicolumn{3}{c}{Temporal} & \multicolumn{3}{c}{Long-video} & \\
\cmidrule(lr){3-7}\cmidrule(lr){8-10}\cmidrule(lr){11-13}
$r$ & Method & V-MME & MVBench & NExT-QA & PercTest & EgoSchema & TempComp. & MotionB. & TOMATO & MLVU & LVB & LVBench & Avg.\\
\midrule

100\% & Full & 65.59 & 68.70 & 82.23 & 73.09 & 65.20 & 74.11 & 61.72 & 34.70 & 62.86 & 60.36 & 39.44 & 62.55\\
\midrule
30\% & VisionZip & 60.30 & 66.28 & \textbf{80.58} & 68.84 & \textbf{65.80} & \textbf{72.72} & 58.39 & \textbf{34.10} & 57.82 & 55.72 & 36.09 & 59.69\\
 & HoliTom & 60.37 & 66.65 & \underline{80.48} & 68.86 & 64.20 & \underline{72.09} & 58.46 & \underline{34.03} & 58.63 & 56.17 & 35.83 & 59.62\\
 & FastVID & 59.41 & 64.73 & 79.18 & 67.63 & 62.00 & 70.89 & 57.17 & 33.56 & 58.75 & 57.22 & 35.96 & 58.77\\
 & VidCom$^2$ & \underline{63.48} & 66.88 & 78.87 & \underline{69.68} & 64.00 & 71.71 & \underline{60.00} & 33.02 & \underline{60.73} & \underline{58.41} & \underline{38.99} & \underline{60.52}\\
 & FlashVID & 59.93 & 65.95 & 79.47 & 67.90 & \underline{65.40} & 71.33 & 57.44 & 32.08 & 58.07 & 55.72 & 36.73 & 59.09\\
 & V-CAST & 60.89 & 65.63 & 79.88 & 68.44 & 63.60 & 71.33 & 58.01 & 32.08 & 59.90 & 56.62 & 37.25 & 59.42\\
 & $\mathrm{VTC}_{Dy}$ & 62.93 & \textbf{67.00} & 80.17 & 69.60 & 63.00 & 69.81 & 59.13 & 31.47 & \textbf{61.67} & \textbf{60.88} & \underline{38.99} & 60.42\\
\rowcolor[gray]{0.94}
 & \textbf{SERA (ours)} & \textbf{63.85} & \underline{66.93} & 80.24 & \textbf{71.26} & 62.40 & 71.14 & \textbf{60.90} & 33.02 & 60.64 & \underline{58.41} & \textbf{39.44} & \textbf{60.75}\\
\midrule
20\% & VisionZip & 58.96 & 64.10 & 79.04 & 67.11 & 62.80 & 69.62 & 56.20 & \underline{33.42} & 57.46 & 53.85 & 35.12 & 57.97\\
 & HoliTom & 58.96 & \underline{65.53} & \underline{79.50} & 67.72 & \underline{63.00} & \textbf{70.82} & 57.42 & \textbf{33.49} & 56.98 & 55.12 & 35.44 & 58.54\\
 & FastVID & 57.07 & 63.63 & 78.35 & 66.59 & 60.60 & 69.37 & 56.55 & 31.54 & 57.21 & 54.90 & 34.93 & 57.34\\
 & VidCom$^2$ & 61.56 & 64.25 & 76.41 & 67.31 & 61.40 & 68.29 & 57.42 & 31.54 & 57.87 & \underline{57.59} & \underline{37.51} & 58.29\\
 & FlashVID & 59.04 & 65.33 & 78.64 & 66.61 & \textbf{64.20} & 69.62 & 56.50 & 31.87 & 57.67 & 54.97 & 34.80 & 58.11\\
 & V-CAST & 58.93 & 64.53 & 78.43 & 66.82 & 61.60 & 70.00 & 56.47 & 30.39 & 57.91 & 55.80 & 36.41 & 57.94\\
 & $\mathrm{VTC}_{Dy}$ & \underline{61.89} & \textbf{65.75} & 79.44 & \underline{68.44} & 60.80 & 68.10 & \underline{58.54} & 31.06 & \textbf{60.86} & \textbf{59.31} & \textbf{37.90} & \underline{59.28}\\
\rowcolor[gray]{0.94}
 & \textbf{SERA (ours)} & \textbf{63.07} & 65.30 & \textbf{79.54} & \textbf{70.41} & 61.60 & \underline{70.51} & \textbf{60.15} & 32.14 & \underline{60.60} & \underline{57.59} & 36.99 & \textbf{59.81}\\
\midrule
12.5\% & VisionZip & 56.19 & 60.48 & 76.95 & 64.36 & 61.40 & 66.39 & 53.78 & 30.12 & 53.22 & 51.38 & 33.96 & 55.29\\
 & HoliTom & 57.04 & \underline{63.63} & 77.57 & 66.03 & \underline{62.00} & \underline{68.73} & 56.10 & \textbf{32.48} & 54.81 & 53.78 & 34.34 & 56.96\\
 & FastVID & 56.15 & 61.28 & 77.04 & 65.21 & 59.60 & 68.67 & 54.88 & 30.66 & 55.12 & 53.93 & 34.02 & 56.05\\
 & VidCom$^2$ & 59.07 & 60.33 & 73.30 & 64.35 & 58.80 & 65.13 & 55.57 & 29.92 & 55.62 & 54.90 & \underline{37.44} & 55.86\\
 & FlashVID & 56.59 & 62.13 & 76.86 & 64.31 & \textbf{63.40} & 68.61 & 54.58 & 30.46 & 54.94 & 53.48 & 33.70 & 56.28\\
 & V-CAST & 56.48 & 60.95 & 76.54 & 64.29 & 60.60 & 67.91 & 55.28 & 30.39 & 56.02 & 54.45 & 34.47 & 56.13\\
 & $\mathrm{VTC}_{Dy}$ & \underline{60.00} & \textbf{63.68} & \textbf{78.20} & \underline{67.20} & 58.60 & 66.71 & \underline{57.79} & 29.65 & \underline{58.32} & \textbf{56.92} & \textbf{38.22} & \underline{57.75}\\
\rowcolor[gray]{0.94}
 & \textbf{SERA (ours)} & \textbf{61.37} & 63.48 & \underline{78.14} & \textbf{69.14} & 59.60 & \textbf{69.68} & \textbf{59.13} & \underline{32.08} & \textbf{59.23} & \underline{56.69} & 36.15 & \textbf{58.61}\\
\midrule
10\% & VisionZip & 54.96 & 58.18 & 75.48 & 62.08 & 59.00 & 65.38 & 52.64 & 29.11 & 52.47 & 49.29 & 33.05 & 53.79\\
 & HoliTom & 55.52 & 61.93 & 76.77 & 64.81 & \underline{61.00} & 67.78 & 54.95 & \underline{31.20} & 53.78 & 52.28 & 33.89 & 55.81\\
 & FastVID & 55.11 & 59.73 & 76.65 & 64.12 & 59.20 & 67.28 & 53.88 & 30.93 & 54.81 & 52.80 & 34.02 & 55.32\\
 & VidCom$^2$ & \underline{58.67} & 59.03 & 71.65 & 62.68 & 57.80 & 64.24 & 54.23 & 29.78 & 54.67 & 54.30 & \textbf{37.57} & 54.97\\
 & FlashVID & 55.44 & 60.65 & 76.09 & 62.86 & \textbf{61.40} & \underline{67.97} & 53.63 & 30.05 & 53.28 & 52.21 & 33.12 & 55.16\\
 & V-CAST & 55.81 & 59.80 & 75.61 & 62.91 & 60.80 & 66.46 & 54.28 & 29.25 & 55.31 & 53.55 & 34.22 & 55.27\\
 & $\mathrm{VTC}_{Dy}$ & 58.26 & \underline{61.98} & \underline{77.14} & \underline{66.05} & 57.00 & 66.01 & \underline{57.07} & 28.57 & \underline{55.62} & \underline{55.80} & \underline{36.80} & \underline{56.39}\\
\rowcolor[gray]{0.94}
 & \textbf{SERA (ours)} & \textbf{60.37} & \textbf{62.73} & \textbf{77.67} & \textbf{68.16} & 59.80 & \textbf{68.61} & \textbf{58.81} & \textbf{31.67} & \textbf{58.18} & \textbf{56.62} & 35.57 & \textbf{58.02}\\
\bottomrule
\end{tabular}}
\end{table*}

With 64-frame inputs, SERA also achieves the highest average accuracy at each of these four retention rates (Table~\ref{tab:qwen-64-additional-means}). Together with Table~\ref{tab:cross-backbone-summary}, these results establish its lead across all seven evaluated budgets.
\zhpara{}

\begin{table}[!htbp]
\centering\small
\setlength{\tabcolsep}{5pt}
\renewcommand{\arraystretch}{1.12}
\caption{\textbf{Additional token budgets with 64 frames.} Qwen3-VL-8B. Columns denote visual-token retention rates; scores are mean accuracy (\%) over eleven equally weighted benchmarks. Bold and underline mark the best and second-best scores in each column.\zhcaption{}}
\label{tab:qwen-64-additional-means}
\begin{tabular*}{\columnwidth}{@{\extracolsep{\fill}}lrrrr@{}}
\toprule
Method & 30\% & 20\% & 12.5\% & 10\% \\
\midrule
VisionZip & 61.24 & 59.95 & 57.04 & 55.68 \\
HoliTom & 61.32 & 60.05 & 58.66 & 57.87 \\
FastVID & 59.19 & 58.60 & 57.68 & 57.10 \\
VidCom$^2$ & 61.98 & 60.22 & 57.35 & 56.45 \\
FlashVID & 60.74 & 59.88 & 57.68 & 56.77 \\
V-CAST & 60.75 & 59.56 & 57.82 & 57.07 \\
$\mathrm{VTC}_{Dy}$ & \underline{62.10} & \underline{61.33} & \underline{59.91} & \underline{59.30} \\
\rowcolor{black!7}
SERA (ours) & \textbf{62.65} & \textbf{61.99} & \textbf{60.57} & \textbf{59.91} \\
\bottomrule
\end{tabular*}
\end{table}
\section{Ablation Design}
\zhpara{}
\label{sec:controlled-analysis}
\label{sec:ablation5-protocol}
The ablations separate three questions: how state and event fidelity complement each other, how representation should guide capacity, and how temporal information guides anchors and event weights. Tables~\ref{tab:ablation-objective-grid}--\ref{tab:ablation-anchor-grid} report results on all eleven benchmarks using Qwen3-VL-8B, 32 frames, and 5\% retention.
\zhpara{}

Comparisons use the same inputs and decoding settings, with matched per-video I/P budgets $K_I$ and $K_P$. The following sections define the changes in each variant; scores follow Sec.~\ref{sec:benchmark-manifests}.
\zhpara{}

\subsection{Balancing state and event fidelity}
\zhpara{}
\label{sec:ablation5-representation}
State-only, Event-only, Mean, and SERA use $A$, $E$, $(A+E)/2$, and $\max(A,E)$, respectively (Table~\ref{tab:ablation-objective-grid}). Each criterion determines regional representatives and costs, spatial cuts, and frame quotas under $K_P$. Anchor positions, retained I tokens, event weights, and normalizers are identical across variants. The State-only solution provides the State reference for the coupling ablation.
\zhpara{}

State-only and Event-only isolate the two reconstruction views. Mean retains both views but removes the imbalance penalty in Eq.~\eqref{eq:balance}.
\zhpara{}

\subsection{Coupling representation and allocation}
\zhpara{}
\label{sec:ablation5-coupling}
Table~\ref{tab:ablation-coupling-grid} distinguishes changing the representative from adapting its spatial support and temporal capacity. The State solution supplies the reference regions and frame quotas. Anchor positions, retained I tokens, event weights, and normalizers are shared throughout.
\zhpara{}

\paragraph{Representative identity.}
\emph{Joint representatives} substitutes the Joint minimizer within each State region, preserving its spatial partition and frame quotas.
\zhpara{}

\paragraph{Spatial granularity.}
\emph{Joint spatial cuts} uses Joint costs to optimize regions and representatives within each State frame quota.
\zhpara{}

\paragraph{Temporal capacity.}
\emph{Joint spatial cuts}, \emph{Uniform quotas}, and SERA use State-derived quotas, an even division of $K_P$, and allocation by the shared Joint objective, respectively. Each optimizes Joint regions and representatives within its frame quotas.
\zhpara{}

\subsection{Temporal guidance at two scales}
\zhpara{}
\label{sec:ablation5-temporal}
Table~\ref{tab:ablation-anchor-grid} separates temporal guidance of scene references from temporal weighting within P-frame reconstruction. Both groups use the same complete SERA reference.
\zhpara{}

\paragraph{Anchor placement.}
The anchor-placement variants retain SERA's anchor count $m$ and I/P budgets for each video. \emph{Uniform anchors} distributes the anchors uniformly over encoded steps. \emph{No planning curvature} replaces $\kappa qs$ with $qs$ for anchor scoring; other planning settings are unchanged.
\zhpara{}

I regions and representatives use the original state cost under $K_I$. P regions use Joint under $K_P$ and the unchanged event-weighting rule $\kappa qs$; $Z_e$ is evaluated over the P stream induced by each placement.
\zhpara{}

\paragraph{P-event weighting.}
The event-weight variants use $s$, $qs$, or $\kappa qs$ with identical anchor positions, retained I tokens, and I/P budgets. Each field has its own whole-P-stream normalizer $Z_e$, while $Z_s$ and other weighting settings are unchanged. Joint determines representatives, spatial cuts, and frame quotas for each field. The two contrasts isolate regional speed ($s$ versus $qs$) and trajectory turning ($qs$ versus $\kappa qs$).
\zhpara{}

\section{Qualitative Evidence and Limitations}
\zhpara{}
\label{sec:qualitative-limits}
\subsection{Effects of representation choices on predictions}
\zhpara{}
\label{sec:paired-controls}
The following Qwen3-VL-8B cases with 32-frame inputs illustrate the effects of representative selection and spatial partitioning on predictions, followed by a failure on temporal order.
\zhpara{}

\paragraph{Representative selection and action recognition.}
At 25\% retention, a MotionBench question asks the model to distinguish twisting from pushing. State representatives produce the incorrect answer \emph{pushing}; replacing them with Joint representatives yields the correct answer \emph{twisting}. The regions, frame quotas, retained I tokens, and total budget are identical. Thus representative selection changes the prediction without changing spatial coverage or token count.
\zhpara{}

\paragraph{Spatial partitioning beyond representative replacement.}
At 12.5\% retention, a NExT-QA question asks how a child moves a pink stool. Both the State solution and Joint representatives within the State regions answer \emph{roll it over}. Adapting the regions using Joint costs, with the same State frame quotas, yields the correct answer \emph{turn it upside down and push}; full SERA also answers correctly. In this case, representative replacement alone does not correct the prediction, whereas adapting the spatial partition does.
\zhpara{}

\paragraph{Failure on immediate action order.}
A MotionBench question asks what a woman does immediately after squeezing a product onto her hand. At 25\% retention, State, Joint representatives, and Joint spatial cuts with State quotas correctly answer \emph{closes the lid of the bottle first}. SERA instead answers \emph{starts applying the product to her face}, confusing a later action with the immediate next action. This case illustrates the gap between the state--event reconstruction objective and the precise action order required by a question.
\zhpara{}

\subsection{Scope and limitations}
\zhpara{}
\paragraph{Task relevance.}
SERA selects tokens independently of the question. Its state--event reconstruction objective may overlook brief events or precise temporal relations needed for a particular answer, as illustrated by the action-order failure above.
\zhpara{}

\paragraph{Representation and optimization.}
Spatial partitions are restricted to a predefined hierarchy, and budget allocation uses an approximate solver. These constraints limit the regions and allocations that SERA can select.
\zhpara{}

\paragraph{Computational and temporal scope.}
SERA compresses tokens after visual encoding, leaving vision-encoder computation unchanged. Its temporal weighting uses neighboring frames, and anchor selection considers the full clip, requiring access to the video before compression.
\zhpara{}

\iflatexml\else\end{CJK*}\fi
\end{document}